\documentclass[10pt,letterpaper]{article}
\ifdefined\pdfminorversion\pdfminorversion=7\fi
\usepackage[T1]{fontenc}
\usepackage[letterpaper,textwidth=6.12in,textheight=9.12in,top=0.9in,footskip=29pt]{geometry}
\usepackage{times,microtype}
\usepackage{amsmath,amssymb}
\usepackage{booktabs,array,graphicx,caption,float,placeins}
\usepackage[round,authoryear]{natbib}
\setcitestyle{citesep={;},aysep={,},yysep={;}}
\usepackage{xurl}
\usepackage[hidelinks,pdfencoding=auto]{hyperref}
\hypersetup{pdftitle={Where Should Observations Enter? Dual-Path Integration for Continuing Sensing with Recurrent Gaussian States},pdfauthor={Huaxi Huang, Jiaming Liu, Xi Zhou, Zhihang Zhong, Le Ma, Xiao Sun}}
\renewcommand{\floatpagefraction}{0.72}
\newcommand{\method}{\textsc{GaussAssim}}
\newcommand{\datasetinc}{\ensuremath{128_{\mathrm{inc}}}}
\newcommand{\nrelLtwo}{\ensuremath{\operatorname{nrel}\!L_2}}

\begin{document}
\begin{center}
{\LARGE\bfseries Where Should Observations Enter?\\[3pt]
Dual-Path Integration for Continuing Sensing\\[3pt]
with Recurrent Gaussian States\par}
\vspace{12pt}
\renewcommand{\thefootnote}{\fnsymbol{footnote}}
{\large Huaxi Huang\textsuperscript{1}\quad Jiaming Liu\textsuperscript{2}\quad
Xi Zhou\textsuperscript{1}\quad Zhihang Zhong\textsuperscript{2}\quad
Le Ma\textsuperscript{1}\quad Xiao Sun\textsuperscript{1,}\footnote{\,Corresponding author: Xiao Sun (\href{mailto:sunxiao@pjlab.org.cn}{sunxiao@pjlab.org.cn})}\par}
\vspace{6pt}
\textsuperscript{1}Shanghai Artificial Intelligence Laboratory, China\par
\textsuperscript{2}Shanghai Jiao Tong University, China
\end{center}

\begin{abstract}
Reconstructing dense unsteady flow fields from sparse measurements near an object is an underdetermined inverse problem, as most of the field is never directly observed.  A common latent-state design for sparse flow reconstruction compresses the available measurements into a single latent state and decodes every requested coordinate from that state.  Although efficient for temporal propagation, this design couples state updating with query readout: when the latent state is the decoder's sole interface to the observations, every query is decoded from the same fused summary.  This raises a central design question: should observations enter the recurrent state, the query readout, or both?
\method{} addresses this question with two observation paths built around a recurrent anisotropic Gaussian field state.  The state path assimilates observations into the Gaussian state for current decoding and subsequent propagation, while the query path uses time-indexed observation tokens to correct each readout without altering that state.  On the ACDM \textit{Inc} and periodic FlowBench benchmarks, \method{} outperforms the compared learned baselines in mean reconstruction error.  Across four evaluation settings, ten-seed factorial comparisons show that each observation path further reduces mean error when the other is active.  All eight conditional gains have pointwise 95\% bootstrap intervals above zero.  Equal-token controls on NURBS show that distinct past observations contribute beyond repeated current frames, while spatial diagnostics associate larger query corrections with higher state-only error.  Together, these results demonstrate conditional reconstruction gains from both recurrent state assimilation and direct query-conditioned observation access in continuing-sensing flow reconstruction.
\end{abstract}

\section{Introduction}
Unsteady flows are rarely measured throughout their domain.  In many diagnostic, monitoring, and control settings, a small set of probes near a solid body records local quantities such as velocity or pressure, while the surrounding field remains unobserved~\citep{willcox2006gappy,manohar2018data,fukami2021voronoi}.  Reconstructing the full velocity--pressure field from these measurements is therefore an underdetermined inverse problem~\citep{everson1995karhunen,santos2023senseiver,williams2024shred}.  We study continuing sensing: the same probe locations and measurement channels provide a new sparse snapshot at each target time, and the model must infer the full field from this evolving observation stream.

Each incoming snapshot can inform both the evolving field estimate and its reconstruction at a particular coordinate. Methods such as Senseiver, FLRONet, and STRIDE fuse measurements into a compact representation before decoding the requested field~\citep{santos2023senseiver,dang2024flronet,tong2026stride}. In recurrent reconstruction, this representation carries information across time. When it also provides the decoder's sole access to observations, every spatial query uses measurements through the same fused representation. This raises a design question: should observation integration for state evolution and coordinate-specific readout share a single interface?

Prediction--correction methods use measurements to update the state estimate~\citep{singh2024semilinear,si2025latentsf,chen2025flowdas}, while sensor-conditioned decoders map encoded measurements to arbitrary coordinates~\citep{santos2023senseiver,tong2026stride}.  Continuous-PDE separates latent evolution from continuous queries starting from partial initial conditions~\citep{janny2024continuous}.  Continuing sensing adds a further choice: an arriving observation can influence subsequent recurrence, remain accessible to the current query, or serve both roles.

\begin{figure*}[t]
    \centering
\includegraphics[width=0.99\textwidth]{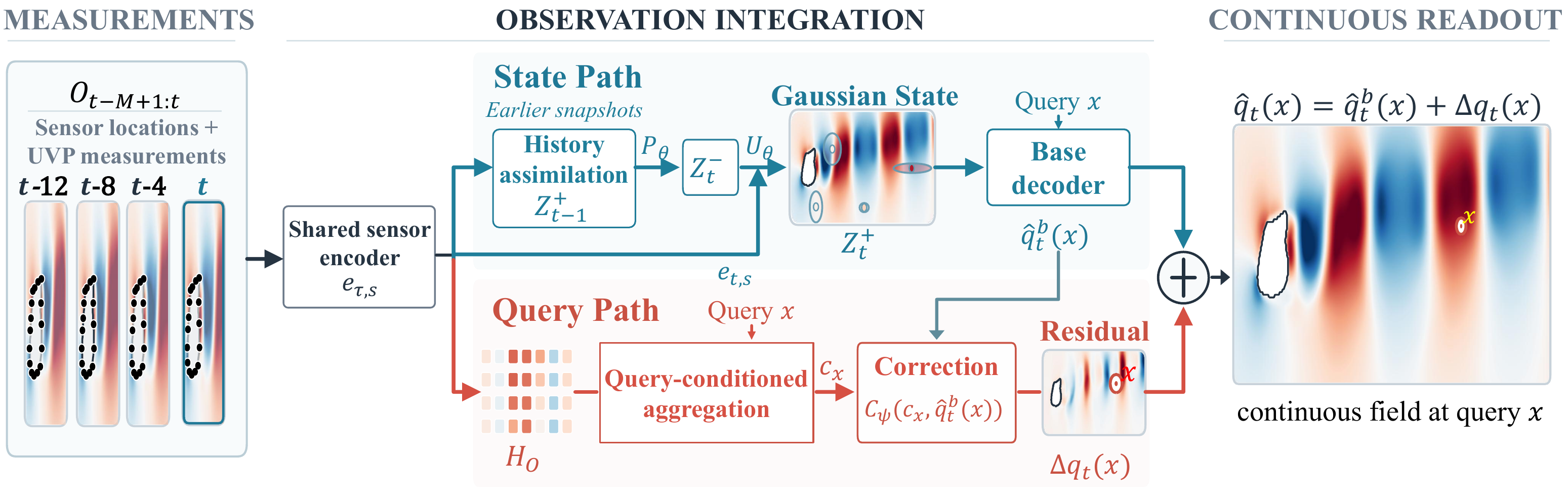}
\caption{\textbf{Dual-path observation integration in \method{}.} Snapshots pair sensor coordinates with UVP measurements; the shared encoder produces per-sensor features for each snapshot. Blue: earlier observations build $Z_{t-1}^+$, then $P_\theta/U_\theta$ propagate/assimilate before Base decoding. Red: time-encoded features form $H_O$ for query-specific correction without state writeback. Both readouts use $x$. Labels use stored frames (stride four); recurrence counts sampled observations. Dots mark sensors, ellipses Gaussian supports. Input $v$ backgrounds are illustrative, not model inputs.}
    \label{fig:method}
\end{figure*}

\method{} realizes both capabilities with a recurrent anisotropic Gaussian field (Figure~\ref{fig:method}). State assimilation updates coordinate-bearing primitives for current decoding and subsequent propagation. Separately, each query retrieves observation tokens to correct the Base prediction without writing back into recurrence. Gaussian primitives provide the spatial representation; the two interfaces determine how observations modify and supplement it.

Do these capabilities remain useful together?  Ten-seed factorial comparisons on Reynolds-held-out ACDM \textit{Inc}~\citep{kohl2026acdm} and three periodic FlowBench families~\citep{tali2024flowbench} show that either path further lowers mean error when the other is active (Section~\ref{sec:analysis}).  Matched readout controls on ACDM \textit{Inc} and NURBS further show that query-conditioned observation aggregation outperforms a shared summary even when both decoders retain coordinate dependence.  Both readouts know the prediction location; accuracy improves when that location also determines how observations are combined. The contributions are threefold:
\begin{itemize}
    \item We introduce a dual-path observation integration framework for continuing sensing that separates observation-driven state updates from direct query-time observation access.
    \item We propose \method{}, a recurrent Gaussian-field method that implements this framework through repeated state assimilation and coordinate-conditioned correction from time-indexed observation tokens, without writing the correction back to the state.
    \item We conduct extensive experiments on ACDM \textit{Inc} and periodic FlowBench, outperforming the compared learned baselines.  Relative to the state-only model, mean reconstruction error decreases by $8.9\%$ on ACDM \textit{Inc} and $22.6\%$ averaged across the three FlowBench families.  Controlled studies further demonstrate additional gains from each path when the other is active and the advantage of query-conditioned aggregation.
\end{itemize}
\section{Related Work}
\label{sec:related}

\paragraph{Temporal sparse-field reconstruction and forecasting.}
ConvLSTM~\citep{shi2015convlstm} and dynamic mode decomposition~\citep{schmid2010dmd} model temporal evolution, while neural operators~\citep{lu2021deeponet,li2021fno} learn maps between function spaces.
For partial observations, delay coordinates~\citep{takens1981detecting} motivate finite sensor histories; SHRED~\citep{williams2024shred,ye2025pyshred} maps such histories to a field representation.
FLRONet~\citep{dang2024flronet}, FieldFormer~\citep{bhardwaj2025fieldformer}, and STRIDE~\citep{tong2026stride} combine temporal encoding with field or coordinate-based decoding; implicit neural fields~\citep{luo2024continuous} and stochastic NODE--DMD~\citep{kim2026stochasticnodedmd} address continuous reconstruction and uncertain dynamics.
Continuous-PDE~\citep{janny2024continuous} evolves latent anchors from partial initial conditions and queries them through a continuous observer.
Unlike open-loop forecasting, continuing sensing retains target-time measurements.
\method{} updates a recurrent field state from observation histories while retaining observation tokens for coordinate-specific reconstruction.

\paragraph{Recursive filtering and learned data assimilation.}
Kalman filtering~\citep{kalman1960filtering} and ensemble filtering~\citep{evensen1994assimilation} combine model evolution with observation-based state updates.
NODA~\citep{singh2024semilinear} learns recursive prediction and correction operators for semilinear PDEs.
Latent-EnSF~\citep{si2025latentsf} aligns encoded states and sparse observations, LD-EnSF~\citep{xiao2026ldensf} also learns latent evolution, and FlowDAS~\citep{chen2025flowdas} uses stochastic interpolants for observation-conditioned state estimation.
These methods use measurements for state estimation and subsequent evolution.
\method{} preserves this role and adds an observation-token correction to the current readout without altering the propagated state.
DiffusionPDE~\citep{huang2024diffusionpde} and FunDPS~\citep{yao2025fundps} instead reconstruct partially observed fields through guided sampling of learned distributions.

\paragraph{Query-conditioned field representations.}
Senseiver~\citep{santos2023senseiver} and STRIDE~\citep{tong2026stride} use coordinate-conditioned decoders over shared observation representations.

Query-conditioned aggregation additionally lets each coordinate select features from encoded observations, as in attentive neural processes (ANPs)~\citep{kim2019anp}.
ANPs combine this deterministic path with a global latent variable that models uncertainty over functions.
In \method{}, the shared representation is an observation-updated Gaussian field state that supports current decoding and is propagated to subsequent observation steps.
A separate query path aggregates time-indexed observation tokens for each coordinate and corrects its output without updating that state.
Matched controls test this recurrent organization and the value of location-specific aggregation.
\label{sec:related-end}
\section{Problem Formulation}
\label{sec:problem}
Let $\Omega_g\subset\mathbb R^2$ be the fluid domain associated with body geometry $g$, and let
$q_t=(u_t,v_t,p_t):\Omega_g\rightarrow\mathbb R^3$ denote the flow state at time $t$.
For $S$ sparse sensors at coordinates $X_s=\{x_s\}_{s=1}^{S}$, we observe
\begin{equation}
    Y_{t-M+1:t}=\left\{y_{\tau,s}=q_\tau(x_s)\right\}_{\substack{\tau=t-M+1,\ldots,t;\\s=1,\ldots,S}}.
    \label{eq:observations}
\end{equation}
Sensors remain fixed within each trajectory and sample the first layer of valid fluid cells adjacent to the body, giving \emph{surface-adjacent} or \emph{near-body} measurements.
Each $y_{\tau,s}\in\mathbb R^3$ contains UVP values, so a window supplies $M S$ measurement vectors paired with their sensor coordinates.

The task is to estimate the target-time field at any query $x\in\Omega_g$:
\begin{equation}
    \hat q_t(x)=F_\theta(x,X_s,Y_{t-M+1:t},g,c).
    \label{eq:task}
\end{equation}
The window includes measurements at the target time $t$, defining reconstruction under continuing sensing. For each such time, $F_\theta$ represents a field over $\Omega_g$ that can be queried continuously in space.

For variable geometries, $g$ contains a body mask, signed distance, fluid fraction, and signed-distance gradients in the sensor/query coordinate frame.
The primary tasks use no condition $c$; geometry-OOD supplies all methods with the known
$c_{Re}=(\log Re-\log100)/(\log1000-\log100)$.

Each channel is normalized using training-trajectory statistics only:
$\tilde q_c=(q_c-m_c)/s_c$.
Here $m_c$ and $s_c$ are the training mean and standard deviation of channel $c\in\{u,v,p\}$, fixed for validation and testing.
We evaluate reconstruction using
\begin{equation}
    \nrelLtwo(\hat q,q)=
    \frac{\left\lVert \operatorname{vec}(\tilde{\hat q}-\tilde q)\right\rVert_2}
    {\max\!\left\{\left\lVert \operatorname{vec}(\tilde q)\right\rVert_2,\epsilon\right\}}.
    \label{eq:nrell2}
\end{equation}
With $\epsilon=10^{-8}$, this training-normalized joint relative error combines all channels and valid fluid cells in one joint norm. We also report per-channel relative errors and raw-unit RMSE.
\label{sec:problem-end}
\section{Method: Dual-Path Observation Integration}
\label{sec:method}

\subsection{Propagate, assimilate, decode, correct}
\label{sec:method-encoder}
Figure~\ref{fig:method} separates recurrent state assimilation from observation-based query correction.
Below, measurements and fields use Section~\ref{sec:problem}'s channel normalization with tildes omitted; inverse normalization recovers physical outputs.
Let $O_\tau=\{(x_s,y_{\tau s})\}_{s=1}^{S}$ denote one sparse snapshot.
For variable geometry, a convolutional encoder maps the geometry grid to a global code $g_{\mathrm{global}}=G_g(g)$; we write $\zeta=[g_{\mathrm{global}},c]$, omitting unavailable components.
The four operations are
\begin{align}
    Z_\tau^- &= P_\theta(Z_{\tau-1}^+,g,\zeta),
    &Z_\tau^+ &= U_\theta(Z_\tau^-,O_\tau,g,\zeta),
    \label{eq:state-path}\\
    \hat q_t^b(x) &= D_\theta(Z_t^+,x,g,\zeta),
    &\hat q_t(x) &= \hat q_t^b(x)+\Delta q_t(x).
    \label{eq:query-path}
\end{align}
State updates affect current decoding and subsequent propagation; $\Delta q_t(x)$ attends to window observations without changing that state.
In the primary experiments, recurrence spans an $M$-snapshot observation window, with independent initialization for overlapping windows. Section~\ref{sec:streaming} also evaluates continuously carried states without window-wise re-initialization.

Both paths share snapshot tokens. In the geometry's normalized coordinate frame, an MLP $E_s$ embeds raw coordinates, measurements, and local geometry; sensor self-attention $A_s$ yields
\begin{equation}
    (e_{\tau s})_{s=1}^{S}=A_s\!\left((E_s([x_s,y_{\tau s},g(x_s)]))_{s=1}^{S}\right).
    \label{eq:sensor-token}
\end{equation}
The shared encoder returns $e_{\tau s}\in\mathbb R^d$, where $d$ is the feature width, for temporally ordered state updates and lag-encoded query tokens. Downstream propagation, assimilation, and query attention have separate parameters; the shared encoder freezes with Base during query-stage training.

\subsection{Recurrent Gaussian state}
\label{sec:method-state}
Building on localized basis functions and Gaussian field representations~\citep{broomhead1988multivariable,kerbl2023gaussian,xing2025gaussianfluids}, we organize the recurrent state as $K$ anisotropic Gaussian primitives for assimilation and continuous decoding:
\begin{equation}
 Z_\tau=\{(\mu_{\tau k},\sigma_{\tau k},a_{\tau k},w_{\tau k},h_{\tau k})\}_{k=1}^{K},
\end{equation}
where $\mu_k$ and $\sigma_k$ encode center and axis-aligned support, $a_k\in\mathbb R^3$ is a normalized UVP amplitude, $w_k$ is a mixture weight, and $h_k\in\mathbb R^d$ is a learned feature used in state updating and decoding. Initialization and both state-update maps output $K$ primitives, each with $d+8$ scalar attributes.
Mean pooling of the first snapshot's self-attended sensor tokens, followed by a context MLP and primitive head, initializes $Z_{t-M+1}^+$.
At each later lag, primitive self-attention predicts a prior $Z_\tau^-$; its features then cross-attend to the current sensor tokens to produce the posterior $Z_\tau^+$.
Both operations update the same packed primitive attributes through bounded residual maps, keeping centers, scales, and weights in valid ranges while allowing amplitudes and latent features to evolve.
Exact maps and update bounds are given in Appendix~\ref{app:implementation}.

At query $x$, primitive support and normalized mixture weights are
\begin{align}
 \phi_k(x)&=\exp\!\left[-\tfrac12\left\lVert(x-\mu_{tk})\oslash\sigma_{tk}\right\rVert_2^2\right],
 &\alpha_k(x)&=\frac{w_{tk}\phi_k(x)}{\sum_j w_{tj}\phi_j(x)+\epsilon}.
\end{align}
Their weighted amplitudes and features form a localized field scaffold,
\begin{equation}
 q_G(x)=\sum_k\alpha_k(x)a_{tk},\qquad
 h_G(x)=\sum_k\alpha_k(x)h_{tk},\qquad
 m_G(x)=\sum_k w_{tk}\phi_k(x).
\end{equation}
A continuous decoder uses Fourier query features $\gamma(x)$~\citep{tancik2020fourier} to predict a residual around this scaffold:
\begin{equation}
 \hat q_t^b(x)=q_G(x)+D_b\!\left(h_G(x),q_G(x),\log(m_G(x)+\epsilon),\gamma(x),g(x),\zeta\right).
 \label{eq:gaussian-readout}
\end{equation}
The residual decoder $D_b$ uses the Gaussian state and query features; the query correction below additionally reads observation tokens directly.
Unlike the UVP coefficients $a_k$, entries of $h_k$ have no assigned physical meaning. Coordinates already permit spatial variation without $h_k$; Appendix~\ref{app:decoder-ablation} tests its additional readout value.
We use $\epsilon=10^{-8}$ in the mixture normalization and log mass for numerical stability.

\subsection{Query-conditioned observation correction}
\label{sec:method-query}
The second interface preserves one token per sensor and lag. With normalized relative offset $\delta_\tau=(\tau-t)/\max\{M-1,1\}$,
\begin{equation}
    m_{\tau s}=P_m(e_{\tau s})+P_t(\delta_\tau),\qquad
    H_O=\operatorname{Enc}_O(\{m_{\tau s}\}_{\tau,s}),
\end{equation}
where $\operatorname{Enc}_O$ applies token layer normalization and lightweight self-attention~\citep{vaswani2017attention}.
$P_m$ is a $d\!\rightarrow\!d$ linear map and $P_t$ a scalar-to-$d$ MLP, with independent weights. The bank $H_O\in\mathbb R^{MS\times d}$ contains one token per sensor and observation time, excluding batch dimensions.
At each coordinate, cross-attention retrieves an observation feature for additive correction:
\begin{align}
    r_x&=P_q(\gamma(x),g(x),\zeta),\\
    c_x&=\operatorname{LN}\!\left(r_x+\operatorname{CrossAttn}(r_x,H_O,H_O)\right),\\
    \Delta q_t(x)&=C_\psi(c_x,\hat q_t^b(x)),\qquad
    \hat q_t(x)=\hat q_t^b(x)+\Delta q_t(x).
    \label{eq:query-correction}
\end{align}
Thus $H_O$ preserves sensor--lag entries outside the Gaussian state, and the query determines which encoded evidence contributes to its correction.
$P_q$ maps the available query features to $r_x\in\mathbb R^d$, attention returns $c_x\in\mathbb R^d$, and $C_\psi$ maps $[c_x,\hat q_t^b(x)]\in\mathbb R^{d+3}$ to three UVP corrections. These field corrections are not Gaussian parameter updates; writing them back requires a field-to-state map, evaluated in Section~\ref{sec:streaming}.

\paragraph{Staged optimization.}
Let $\ell$ denote mean-squared error over sampled fluid queries and the three normalized channels.
Base training minimizes
\[
    \mathcal L_{\mathrm{base}}=\ell(\hat q_t^b,q_t)+\lambda_G\ell(q_G,q_t),
\]
optionally preceded by scaffold warm-up using $\ell(q_G,q_t)$ alone.
We then freeze the validation-selected Base, including the shared sensor encoder, and train the query module to minimize $\mathcal L_{\mathrm{query}}=\ell(\hat q_t^b+\Delta q_t,q_t)$.
Zero initialization of the correction output starts this stage exactly at the Base prediction, so query-specific corrections are learned against a fixed state readout.
Schedules and $\lambda_G$ are specified in Appendix~\ref{app:implementation}.

At inference, the model is called on batches of query coordinates; each call computes $Z_t^+$ and $H_O$ from the $M$ snapshots and shares them across the queries in that batch.
\label{sec:method-end}
\section{Experiments}
\label{sec:experiments}
\label{sec:protocol}

\subsection{Evaluation protocol}
We test three questions: \textbf{Q1}, reconstruction accuracy across held-out intervals and trajectories; \textbf{Q2}, whether each path adds value with the other active and how queries should read observations; and \textbf{Q3}, the value of history beyond current measurements and token count.

\paragraph{Tasks.}
Periodic FlowBench~\citep{tali2024flowbench} comprises NURBS, Harmonics, and Skeleton families, with $512\times128$ UVP reconstruction from geometry-specific S16/M4 observations.
A fixed pretraining screen on ground-truth $v$ over frames $[60,240)$ retains trajectories with best nonzero-lag correlation at least $0.8$ and one-cycle discrepancy at most $0.4$; this dense screen is never a model input.
This 180-frame interval reduces initial-development effects and extends near the 242-frame recordings' end. Appendix~\ref{app:outside-screen} explains its selection and evaluates times outside it.
Contiguous 84/8/8\% windows then train, validate, and test each retained geometry--Re trajectory with target-time sparse observations; the test intervals contain 1,816 NURBS, 1,944 Harmonics, and 1,064 Skeleton fields per seed.

The second uses the public ACDM \textit{Inc} subset~\citep{kohl2026acdm} (denoted \datasetinc{}): 91 PhiFlow trajectories~\citep{holl2024phiflow} on a fixed cylinder geometry, spanning $Re=100,110,\ldots,1000$ with 1,300 UVP snapshots each.
Complete trajectories follow a fixed Reynolds-stratified 70/10/11 train/validation/test split.
The sensing protocol supplies $S=16$ fixed near-body sensors over $M=4$ snapshots for dense $(u,v,p)$ reconstruction on a $128\times64$ grid.
The main evaluator scores all 6,039 eligible post-startup test fields per seed, measuring cross-trajectory reconstruction at nine interior and two endpoint Reynolds cases.
Appendix~\ref{app:protocols} details data and sensor protocols.

Our models use $K=64$ Gaussian primitives and feature width $d=96$, giving 104 attributes per primitive; Appendix~\ref{app:implementation} provides the architecture and optimization settings.

\paragraph{Comparisons and evaluation.}
Tables~\ref{tab:flowbench-periodic}--\ref{tab:128inc} compare cited reconstruction methods. Cylinder PySHRED/\allowbreak Senseiver adapt released code; others use local task adaptations, including architecture-inspired controls (Appendix~\ref{app:baselines}). Three Gaussian-decoder controls omit query correction: \emph{Current-frame encoding} uses $O_t$; \emph{Joint-window encoding} jointly encodes $O_{t-M+1:t}$; \emph{Recurrent assimilation} propagates and updates a state across that window.
The primary learned comparisons share observations, normalization, splits, scored fields, and 45 training epochs with three seeds. Gappy POD and guided-diffusion protocols are in Appendix~\ref{app:gappy}.
Field-output models train with channel-balanced MSE on 4,096 fluid queries; PySHRED uses MSE on 128 standardized POD coefficients for training and checkpoint selection.
All models are scored by the same joint and channelwise normalized field errors.
Sensor installations are fixed, as in \citet{willcox2006gappy}: common coordinates across ACDM trajectories, one layout per FlowBench geometry. Appendix~\ref{app:layouts} tests layout transfer after random-layout training, without fine-tuning.

\subsection{Q1: Does dual-path integration improve reconstruction?}
\label{sec:reconstruction-results}
\paragraph{The dual path improves all three periodic families.}
Adding query correction to the recurrent Gaussian state lowers error from $0.1043$ to $0.0777$ on NURBS, from $0.1202$ to $0.0929$ on Harmonics, and from $0.1201$ to $0.0961$ on Skeleton (Table~\ref{tab:flowbench-periodic}).
The three-family mean falls from $0.1149$ to $0.0889$, below the compared learned methods. Each family trains a separate model shared across its geometries; Q2 tests the observation factors within each family and ACDM.

\begin{table}[!t]
\centering
\small
\caption{Periodic FlowBench (S16/M4): frame-equal normalized relative error on complete test intervals, mean $\pm$ sample SD over three seeds. Models are shared within families; Gaussian controls omit query correction. Lower is better. $^{\dagger}$Architecture-inspired local controls (Appendix~\ref{app:baselines}).}
\label{tab:flowbench-periodic}
\setlength{\tabcolsep}{5pt}
\begin{tabular*}{\linewidth}{@{\extracolsep{\fill}}lrrrr@{}}
\toprule
Method & NURBS & Harmonics & Skeleton & Average \\
\midrule
\multicolumn{5}{@{}l}{\textit{Compared baselines}} \\
ConvLSTM~\citep{shi2015convlstm} & 0.1823 $\pm$ 0.0057 & 0.1885 $\pm$ 0.0072 & 0.2224 $\pm$ 0.0070 & 0.1977 \\
Senseiver~\citep{santos2023senseiver} & 0.1262 $\pm$ 0.0061 & 0.1536 $\pm$ 0.0221 & 0.1530 $\pm$ 0.0030 & 0.1442 \\
FLRONet$^{\dagger}$~\citep{dang2024flronet} & 0.1122 $\pm$ 0.0028 & 0.1226 $\pm$ 0.0031 & 0.1283 $\pm$ 0.0071 & 0.1210 \\
FieldFormer$^{\dagger}$~\citep{bhardwaj2025fieldformer} & 0.1071 $\pm$ 0.0043 & 0.1199 $\pm$ 0.0094 & 0.1293 $\pm$ 0.0103 & 0.1188 \\
S-NOT$^{\dagger}$~\citep{liu2026snot} & 0.1093 $\pm$ 0.0016 & 0.1147 $\pm$ 0.0066 & 0.1199 $\pm$ 0.0069 & 0.1146 \\
\midrule
\multicolumn{5}{@{}l}{\textit{Gaussian controls (this work)}} \\
Current-frame encoding & 0.1353 $\pm$ 0.0031 & 0.1431 $\pm$ 0.0033 & 0.1595 $\pm$ 0.0048 & 0.1460 \\
Joint-window encoding & 0.1329 $\pm$ 0.0064 & 0.1289 $\pm$ 0.0096 & 0.1353 $\pm$ 0.0030 & 0.1324 \\
Recurrent assimilation & 0.1043 $\pm$ 0.0041 & 0.1202 $\pm$ 0.0027 & 0.1201 $\pm$ 0.0009 & 0.1149 \\
\midrule
\textsc{GaussAssim} & \textbf{0.0777 $\pm$ 0.0010} & \textbf{0.0929 $\pm$ 0.0050} & \textbf{0.0961 $\pm$ 0.0112} & \textbf{0.0889} \\
\bottomrule
\end{tabular*}
\end{table}

\begin{figure}[t]
  \centering
  \includegraphics[width=\linewidth]{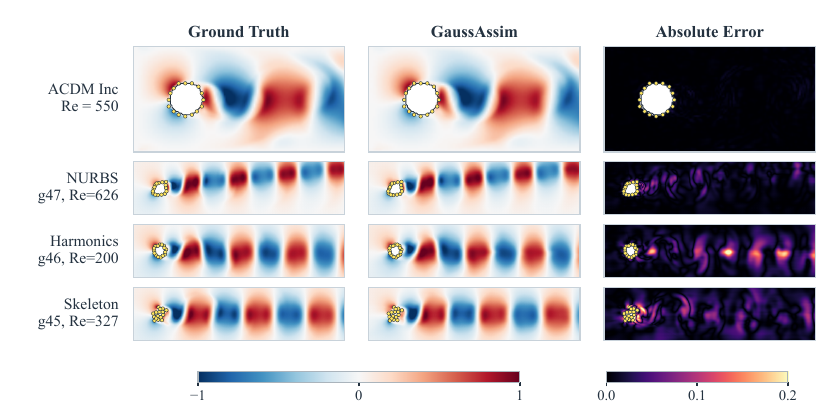}
  \caption{\textbf{Cross-dataset reconstruction.} Transverse velocity and error, normalized by the case's 99.5th percentile of $|v|$, with shared color scales and undistorted grid aspect ratios. Middle cylinder and median FlowBench test cases/frames were fixed before inspecting predictions. Yellow markers show the 16 sensors.}
  \label{fig:flowbench-qualitative}
\end{figure}

Figure~\ref{fig:flowbench-qualitative} shows coherent wake phase and vortex spacing across the fixed cylinder and three shape families; reconstruction errors concentrate around thin shear layers and small wake features.

\paragraph{Accuracy extends to Reynolds-held-out trajectories.}
\label{par:acdm-results}
Across 6,039 ACDM fields, \method{} has the lowest learned-model mean, $0.0195\pm0.0026$, versus $0.0214\pm0.0015$ for recurrent assimilation and $0.0256\pm0.0047$ for joint-window encoding (Table~\ref{tab:128inc}). All three channel errors decrease relative to these controls; the largest gain over joint-window encoding is on $v$ (Appendix~\ref{app:gappy}). Paired intervals support gains over joint-window encoding and S-NOT; differences from current-frame encoding and recurrent assimilation are unresolved. Four-frame Gappy POD improves on current-frame fitting but remains less accurate ($0.1595$), supporting learned reconstruction beyond a linear sensor-history model.

On 220 common ACDM fields (seed 123), \method{} gives $0.01856$, versus $0.07919$ for DiffusionPDE~\citep{huang2024diffusionpde} and $0.11942$ for FunDPS~\citep{yao2025fundps}. Its full-field and regional gains support reconstruction beyond sensor fitting (Appendix~\ref{app:diffusion}, Table~\ref{tab:diffusion}). Appendix~\ref{app:additional-evidence} reports physical, robustness, and efficiency diagnostics.

\begin{table}[!t]
\centering\small
\caption{\textbf{ACDM reconstruction comparisons over all 6,039 test fields.} Joint training-normalized error, lower is better. Learned models report three-seed mean $\pm$ sample SD; Gappy POD uses one validation-selected fit with one (M1) or four (M4) frames. $^{\dagger}$Local architecture-inspired controls; channel errors and protocols are in Appendices~\ref{app:baselines} and~\ref{app:gappy}.}
\label{tab:128inc}
\setlength{\tabcolsep}{2pt}
\begin{tabular*}{0.78\linewidth}{@{\extracolsep{\fill}}lr@{}}
\toprule
Method & Joint error\\
\midrule
Gappy POD-M1~\citep{willcox2006gappy} & 0.1917\\
Gappy POD-M4~\citep{willcox2006gappy} & 0.1595\\
PySHRED~\citep{ye2025pyshred} & $0.0563\pm0.0026$\\
Senseiver~\citep{santos2023senseiver} & $0.0547\pm0.0004$\\
S-NOT$^{\dagger}$~\citep{liu2026snot} & $0.0254\pm0.0015$\\
FieldFormer$^{\dagger}$~\citep{bhardwaj2025fieldformer} & $0.0227\pm0.0004$\\
\midrule
\multicolumn{2}{@{}l}{\textit{Gaussian controls (this work)}}\\
Current-frame encoding & $0.0201\pm0.0040$\\
Joint-window encoding & $0.0256\pm0.0047$\\
Recurrent assimilation & $0.0214\pm0.0015$\\
\midrule
\method{} & $\mathbf{0.0195\pm0.0026}$\\
\bottomrule
\end{tabular*}
\end{table}

\paragraph{Extended settings.}
Appendix~\ref{app:extensions} examines restricted-ALE propagation and pressure-only sensing; Appendix~\ref{app:geomood} tests geometry-OOD. ALE improves Harmonics but has higher ACDM error, indicating task-dependent propagation benefits.
\label{sec:experiments-end}
\section{Mechanism: How Do the Two Paths Contribute?}
\label{sec:analysis}

\subsection{Q2: Are both paths useful under matched interventions?}
To test whether both paths remain useful together, a ten-seed factorial compares all four assimilation/query combinations (Table~\ref{tab:dual-path}). Within each state setting, query-on trains correction on a frozen, validation-selected Base30 for 15 epochs; query-off continues Base training for 15 epochs. Observations, splits, and epoch budgets match.

\begin{table}[!t]
\centering
\small
\caption{\textbf{Two observation factors across four settings.} All cells use first-snapshot initialization; $a$ enables repeated assimilation and $b$ query correction. Values are case-equal mean $\pm$ sample SD over ten seeds (1--10). Cases/frames per model are 11/6,039 (ACDM \textit{Inc}), 84/1,816 (NURBS), 83/1,944 (Harmonics), and 53/1,064 (Skeleton), covering each complete test interval.}
\label{tab:dual-path}
\setlength{\tabcolsep}{3.5pt}
\begin{tabular*}{\linewidth}{@{\extracolsep{\fill}}ccrrrr@{}}
\toprule
$a$ & $b$ & ACDM \textit{Inc} & NURBS & Harmonics & Skeleton \\
\midrule
0 & 0 & 0.0251 $\pm$ 0.0028 & 0.1228 $\pm$ 0.0076 & 0.1336 $\pm$ 0.0059 & 0.1480 $\pm$ 0.0050 \\
0 & 1 & 0.0216 $\pm$ 0.0025 & 0.0879 $\pm$ 0.0025 & 0.1007 $\pm$ 0.0045 & 0.1063 $\pm$ 0.0039 \\
1 & 0 & 0.0241 $\pm$ 0.0021 & 0.0989 $\pm$ 0.0043 & 0.1158 $\pm$ 0.0076 & 0.1177 $\pm$ 0.0071 \\
1 & 1 & \textbf{0.0200 $\pm$ 0.0018} & \textbf{0.0779 $\pm$ 0.0045} & \textbf{0.0878 $\pm$ 0.0034} & \textbf{0.0895 $\pm$ 0.0049} \\
\bottomrule
\end{tabular*}
\end{table}

\begin{figure}[!t]
  \centering
  \includegraphics[width=\textwidth,trim=0 0 0 6bp,clip]{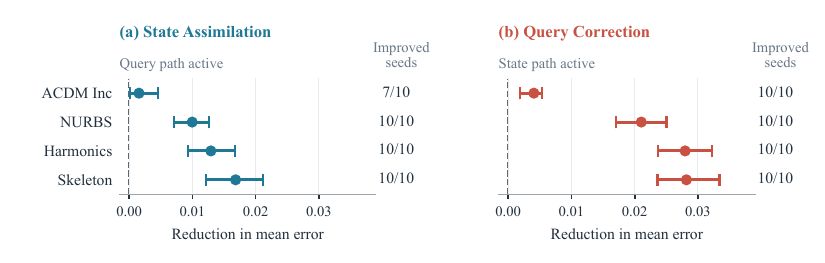}
  \caption{\textbf{Each path retains value with the other active.} Points and bars show case-equal error reductions and crossed seed$\times$case 95\% bootstrap intervals; positive values favor retaining the path. Counts indicate improving seeds. Intervals are pointwise, without multiple-comparison adjustment.}
  \label{fig:conditional-effects}
\end{figure}

Either path lowers mean error with the other active in all four settings; all eight paired intervals are positive (Figure~\ref{fig:conditional-effects}). Gains hold in 10/10 seeds per FlowBench family; ACDM has 10/10 for query correction and 7/10 for assimilation. Both interfaces therefore remain useful when combined. Case-equal weighting and crossed seed/case intervals differ from Q1's three-seed frame averages (Appendix~\ref{app:protocols}).

\paragraph{Controlling the additional readout capacity.}
To separate observation access from readout capacity, Table~\ref{tab:tokenfree-factorial} compares Q with token-free N, which receives coordinates, geometry, and Base predictions. N/Q share a frozen Base and match active head sizes within $0.2\%$. Q reduces error by $4.51$--$30.55\%$, improving all three seeds under both assimilation settings. Direct observation access therefore makes correction more effective than the tested equally sized token-free head (Appendix~\ref{app:tokenfree}).
\begin{table}[!htbp]
\centering\small
\caption{\textbf{Observation access beyond additional readout capacity.} Three-seed mean $\pm$ sample SD with equal case weights. C continues Base training; N/Q freeze the same Base. Assimilation is off/on after initialization. ACDM uses 6,039 fields; FlowBench uses targets 228--240.}
\label{tab:tokenfree-factorial}
\setlength{\tabcolsep}{3pt}
\begin{tabular*}{\linewidth}{@{\extracolsep{\fill}}lcccc@{}}
\toprule
Setting & Assimilation & No query (C) & Token-free (N) & Query access (Q)\\
\midrule
ACDM & Off & $0.02450\pm0.00312$ & $0.02138\pm0.00207$ & $0.02041\pm0.00175$\\
 & On & $0.02519\pm0.00251$ & $0.02240\pm0.00414$ & $0.02072\pm0.00387$\\
NURBS & Off & $0.12422\pm0.00530$ & $0.11458\pm0.00351$ & $0.08743\pm0.00337$\\
 & On & $0.09705\pm0.00318$ & $0.10096\pm0.00689$ & $0.07994\pm0.00826$\\
Harmonics & Off & $0.13405\pm0.00635$ & $0.13305\pm0.01490$ & $0.10043\pm0.00542$\\
 & On & $0.11704\pm0.00806$ & $0.11579\pm0.00755$ & $0.08823\pm0.00243$\\
Skeleton & Off & $0.14587\pm0.00632$ & $0.15040\pm0.00828$ & $0.10445\pm0.00096$\\
 & On & $0.12161\pm0.00967$ & $0.12684\pm0.01043$ & $0.09302\pm0.00688$\\
\bottomrule
\end{tabular*}
\end{table}

\subsection{Q3: Do past observations add useful information?}
To distinguish historical information from token count, we train both NURBS paths with four input controls (Table~\ref{tab:nurbs-temporal-information}). Ordered M4 outperforms current-only and repeated-current inputs with positive paired intervals: past observations add information beyond duplicating current measurements. Past-only achieves $0.0739$ after one unobserved propagation step, with no resolved difference from M4. On ACDM, changing only query history while retaining the M4 state yields no resolved M4/M1/repeated-current difference over 220 fields per seed. These controls establish useful history in NURBS; additional ACDM query-history gains remain unresolved given its M4 state (Appendix~\ref{app:architectural-temporal}).

\begin{table}[!htbp]
\centering
\small
\caption{NURBS temporal-information controls over complete intervals: geometry-equal mean $\pm$ seed standard deviation (three seeds, 84 geometries). Both paths train with the listed window. $\Delta$ is row minus ordered M4 under paired crossed seed$\times$geometry resampling.}
\label{tab:nurbs-temporal-information}
\setlength{\tabcolsep}{3.0pt}
\begin{tabular*}{\linewidth}{@{\extracolsep{\fill}}llrr@{}}
\toprule
Input & Observations & Joint $\nrelLtwo$ & $\Delta$ [95\% interval] \\
\midrule
Current only & $O_t$ & 0.0914 $\pm$ 0.0039 & 0.0153 [0.0117, 0.0196] \\
Repeated current & $O_t\!\times4$ & 0.0844 $\pm$ 0.0033 & 0.0083 [0.0039, 0.0135] \\
Past only & $O_{t-16},O_{t-12},O_{t-8},O_{t-4}$ & \textbf{0.0739 $\pm$ 0.0024} & -0.0023 [-0.0052, 0.0015] \\
Ordered M4 & $O_{t-12},O_{t-8},O_{t-4},O_t$ & 0.0761 $\pm$ 0.0013 & reference \\
\bottomrule
\end{tabular*}
\end{table}

\subsection{Spatial and temporal roles}
\label{sec:spatial-analysis}
\begin{figure}[!t]
\centering
\includegraphics[width=\linewidth]{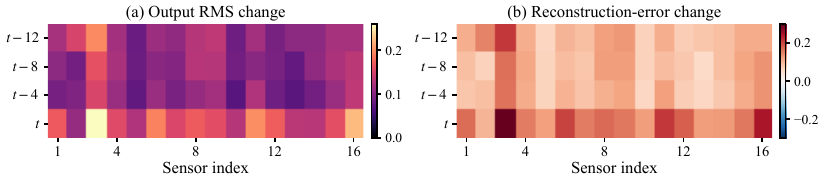}
\caption{\textbf{Which observations affect the final field?} Each cell replaces one sensor's UVP reading at one input time; both paths then reconstruct the same target $t=234$. Left: RMS output change; right: change in relative error, positive when accuracy worsens. Values average three seeds for one NURBS case; UVP is training-normalized.}
\label{fig:sensor-sensitivity}
\end{figure}

Inference-time interventions locate each path's benefits. State benefit compares repeated assimilation with initialization only, with correction off; query benefit compares corrected and uncorrected assimilated outputs. Removing assimilation increases error more at later M4 steps. Query corrections correlate with Base error ($0.748$ ACDM, $0.738$ NURBS), and the paths' top-20\% benefit regions overlap partially (Jaccard $0.228/0.181$; independent-set reference $0.111$). Thus, corrections concentrate near inaccurate Base regions, while the paths have non-identical benefit distributions (Appendix~\ref{app:runtime-roles}).
To identify influential observations, we replace each sensor/time reading with training-channel means and recompute both paths: 64 interventions per case/seed, nine FlowBench cases, three seeds (Figure~\ref{fig:sensor-sensitivity}). Mean output sensitivity peaks at the current input on NURBS/Harmonics and the earliest on Skeleton, demonstrating task-dependent history use within this panel (Appendix~\ref{app:sensitivity}).

\subsection{Query-conditioned observation aggregation}
\label{sec:readout-attribution}
After testing direct observation access, we ask whether aggregation should depend on the query. Table~\ref{tab:readout-attribution} uses a separate set of N/S/Q heads trained under a common protocol, distinct from Table~\ref{tab:tokenfree-factorial}. S supplies one shared summary to a coordinate-dependent decoder; Q aggregates separately for each location. Both share a frozen Base, encoder/decoder architectures, paired initializations, and 15-epoch training, with parameter counts within $0.05\%$ (token-free N/Q: $0.2\%$).

\begin{table}[!htbp]
\centering
\small
\caption{\textbf{Query-conditioned aggregation improves a fixed state readout.} N/S/Q are trained specifically for this matched-readout study, separately from the factorial extension in Table~\ref{tab:tokenfree-factorial}. Case-equal $\nrelLtwo$ (mean $\pm$ sample SD, three seeds); 1,816 NURBS and 6,039 ACDM test fields per seed. The two prespecified $S-Q$ comparisons use paired seed$\times$case bootstrap intervals at 97.5\% marginal coverage (Bonferroni adjustment). B0 is the frozen, uncorrected Base before head training.}
\label{tab:readout-attribution}
\setlength{\tabcolsep}{5pt}
\begin{tabular}{@{}lcc@{}}
\toprule
Readout / contrast & NURBS & ACDM \textit{Inc} \\
\midrule
B0: frozen Base & $0.11142\pm0.00609$ & $0.02957\pm0.00427$ \\
N: no observation tokens & $0.10090\pm0.00675$ & $0.02196\pm0.00252$ \\
S: shared observation summary & $0.08479\pm0.00829$ & $0.02210\pm0.00220$ \\
Q: query-conditioned aggregation & $\mathbf{0.07940\pm0.00621}$ & $\mathbf{0.02045\pm0.00226}$ \\
\midrule
$S-Q$ & $0.00539$ & $0.00165$ \\
Adjusted interval & $[0.00297, 0.00803]$ & $[0.00105, 0.00228]$ \\
\bottomrule
\end{tabular}
\end{table}

Q reduces S error by $6.36\%$ on NURBS and $7.48\%$ on ACDM, with positive adjusted intervals and gains in all three seeds. Positive case medians ($0.00537/0.00159$) and gains on 82/84 geometries and 11/11 Reynolds cases after seed averaging support broadly distributed improvement. Since S already decodes with coordinates, Q's advantage establishes the value of using location during observation aggregation, beyond using it only to generate outputs (Appendix~\ref{app:readout-attribution}).

Paired evaluation of the ten-seed factorial checkpoints confirms that correction improves existing state predictions: all ten seeds improve across four settings with states, inputs, and weights fixed, and seed-averaged gains are positive in every case (Appendix~\ref{app:readout-attribution}).

Gaussian states\label{par:latent-state} give $8.19\%$ lower mean ACDM error than equal-sized latent tokens retaining both paths. Appendix~\ref{app:latent-state} specifies training schedules, capacity, validation selection, and per-seed results.

\subsection{Streaming recurrence and correction feedback}
\label{sec:streaming}
To test sustained recurrence and correction feedback, ACDM models initialize once and assimilate 1,300 observations, with query access to the latest four. Feedback projects corrections at 256 anchors into Gaussian amplitude updates, scaled by $0.1$ or $0.3$ before the next transition. All variants share validation stopping and checkpoint-selection rules within 240 epochs.

\begin{table}[!htbp]
\centering\small
\caption{\textbf{Streaming without re-initialization.} Three-seed mean $\pm$ sample SD over 6,039 ACDM fields (targets 203, 205, $\ldots$, 1299); lower is better.}
\label{tab:streaming}
\begin{tabular}{lccc}
\toprule
Feedback & None & Strength 0.1 & Strength 0.3\\
\midrule
Error & $\mathbf{0.05005\pm0.00091}$ & $0.05340\pm0.00507$ & $0.05311\pm0.00297$\\
\bottomrule
\end{tabular}
\end{table}

Non-writeback attains the lowest mean error (Table~\ref{tab:streaming}), supporting separation of output correction from state evolution in this comparison. Its early/middle/late errors, $0.05845/0.04588/0.04583$ over successive thirds of one run, support stable long-horizon reconstruction without re-initialization (Appendix~\ref{app:streaming}).
\FloatBarrier
\section{Discussion}
\label{sec:discussion}
The results support treating recurrent assimilation and query-specific observation access as distinct, jointly useful operations. Matching readout capacity and coordinate-dependent decoding leaves an advantage for query-dependent aggregation, identifying a concrete role for spatial conditioning before prediction. Future work includes spatially coupled or physics-aware correction, variable-history training, temporal interpolation, and downstream evaluation through force estimation, flow-control state estimation, and experimental measurements.
\label{sec:discussion-end}
\section{Conclusion}
We introduced \method{} for unsteady flow reconstruction from sparse near-body measurements under continuing sensing.
Its dual-path design combines recurrent Gaussian state assimilation with query-conditioned observation access, separating updates carried into subsequent steps from corrections confined to the current readout.
Experiments on ACDM \textit{Inc} and periodic FlowBench demonstrate competitive reconstruction accuracy, with each observation path providing further gains when the other is active.
Matched readout controls further show that query-dependent observation aggregation improves on a shared summary that already supports coordinate-dependent decoding.
Together, these findings highlight the value of designing both where observations enter a recurrent reconstructor and how each query accesses them.
\label{page:main-end}

\FloatBarrier
\subsection*{AI use statement}
Generative AI assisted coding, experimental design and analysis, and manuscript editing.
The authors reviewed the outputs and take full responsibility for this work.

\subsection*{Reproducibility statement}
Appendices~\ref{app:protocols}--\ref{app:additional-evaluations} describe data processing, experimental protocols, and implementation details.
Code and configurations will be publicly released upon acceptance.

\clearpage
\appendix
\section*{Appendix}
\label{page:appendix-start}
\renewcommand{\floatpagefraction}{0.9}
\raggedbottom
\section{Supplementary Overview and Experimental Protocols}
\label{app:protocols}

\paragraph{Task and notation.}
For a fluid domain $\Omega_g$ and field $q_t=(u_t,v_t,p_t):\Omega_g\rightarrow\mathbb R^3$, each reconstruction uses four ordered snapshots from 16 fixed, surface-adjacent sensors to estimate $q_t(x)$ at dense coordinates $x\in\Omega_g$.
The cylinder window uses consecutive stored snapshots $(O_{t-3},O_{t-2},O_{t-1},O_t)$; the FlowBench periodic protocol uses a four-frame lag stride, $(O_{t-12},O_{t-8},O_{t-4},O_t)$.
The window includes target-time measurements, so the primary task is continuing-sensing reconstruction rather than open-loop forecasting.
Sensors, queries, geometry fields, and Gaussian centers share one normalized coordinate frame.

\paragraph{Method and controlled factors.}
\method{} initializes 64 anisotropic Gaussian primitives from the first snapshot, alternates learned propagation with sensor-to-state assimilation over the remaining three lags, and decodes the final posterior into a base field.
A separate query path reads all time-indexed observation tokens and adds a coordinate-specific residual that is not written back to recurrence.
The matched $2\times2$ study varies initialization-only versus repeated assimilation, and no query correction versus query correction; all cells initialize from the first observation.

\paragraph{Metrics and statistical unit.}
After train-only channel normalization, the headline error is
$\nrelLtwo=\lVert\operatorname{vec}(\tilde{\hat q}-\tilde q)\rVert_2/\max\{\lVert\operatorname{vec}(\tilde q)\rVert_2,10^{-8}\}$ over all UVP channels and valid fluid cells.
Lower is better.
Frames are first aggregated within each model-seed--test-case cell; crossed intervals then resample model seeds and test cases, grouped by Reynolds trajectory or geometry.
FlowBench test intervals share geometry identities with training; the cylinder test trajectories have held-out Reynolds numbers.

\subsection{Dataset summary}
\begin{table}[!htbp]
\centering
\small
\caption{Dataset and protocol summary. ``Rows'' denotes independent FlowBench geometry--Re trajectories.}
\begin{tabular}{lrrrrl}
\toprule
Setting & Grid & Channels & Geom. & Rows & Split unit \\
\midrule
$128_{\mathrm{inc}}$ & $128\!\times\!64$ & $u,v,p$ & 1 & 91 & trajectory (70/10/11) \\
Periodic NURBS & $512\!\times\!128$ & $u,v,p$ & 84 & 227 & time within row \\
Periodic Harmonics & $512\!\times\!128$ & $u,v,p$ & 83 & 243 & time within row \\
Periodic Skeleton & $512\!\times\!128$ & $u,v,p$ & 53 & 133 & time within row \\
\bottomrule
\end{tabular}
\end{table}

\subsection{Cylinder-data provenance and split}
$128_{\mathrm{inc}}$ is the public Inc subset released with ACDM~\citep{kohl2026acdm}, distributed through the mediaTUM record
\href{https://doi.org/10.14459/2024mp1734798}{10.14459/2024mp1734798}.
The archived metadata identifies PhiFlow 2.0.3~\citep{holl2024phiflow}, a physical domain $[0,4]\times[0,2]$, a diameter-$0.6$ cylinder centered at $(1,1)$, inflow speed $0.5$, viscosity $\nu=0.3/Re$, and source time step $\Delta t=0.05$.
Released $256\times128$ simulations are downsampled to $128\times64$.

We remove the first 200 stored frames, use frame stride two, and compute each channel's mean and standard deviation from valid fluid cells in the 70 training trajectories only.
The 16 sensor coordinates are fixed surface-adjacent first-fluid-layer points and are identical across Reynolds trajectories because the geometry is fixed.
The test set contains $Re=100,190,\ldots,910,1000$: nine cases lie inside the sampled range and the two endpoints test the range boundaries.
The external comparison and ten-seed factorial both score every eligible post-startup test field (6,039 fields per model seed).
The architectural and query-history controls in Appendix~\ref{app:architectural-temporal} compare models on 20 fields per trajectory (220 fields per seed); the matched readout study in Appendix~\ref{app:readout-attribution} uses all 6,039 fields.

\subsection{FlowBench processing and periodic cohort construction}
\label{app:periodic-cohort}
We use the public $1024\times256$ FlowBench release~\citep{tali2024flowbench} and deterministically average each $2\times2$ block to $512\times128$ for flow and geometry arrays.
The body mask, signed distance, fluid fraction, and signed-distance gradients share one normalized coordinate frame with sensors and queries.
For each geometry, candidate probes are fluid-cell centers in the first 8-neighbor layer adjacent to the solid mask; deterministic farthest-point sampling selects 16 approximately uniform candidates.
The resulting geometry-specific coordinates are fixed across Reynolds numbers, frames, epochs, and splits and are normalized by the same grid extents as query coordinates.

Periodicity is measured on a spatially subsampled $v$ field over frames $[60,240)$.
Preliminary flow-evolution diagnostics motivated excluding the first 60 frames to reduce initial-development effects and using a common 180-frame interval near the end of the 242-frame recordings. Appendix~\ref{app:outside-screen} reports frozen-model evaluations before and after this screening interval.
After subtracting the temporal mean, we retain a row when its best nonzero-lag normalized correlation is at least $0.8$ and its one-cycle normalized discrepancy is at most $0.4$.
The resulting fixed criterion defines the cohort used throughout the periodic benchmark.
All retained rows use contiguous 84/8/8\% train/validation/test windows, target-time sparse measurements remain available, and the full-interval evaluator scores every eligible test frame.
Dense fields supply supervised reconstruction targets, the deterministic cohort screen, and evaluation; they are never learned-model inputs.

\subsection{Statistical aggregation}
For the primary factorial and temporal-information tests, frames are first aggregated within each model-seed--test-case cell.
Let $e_{absg}$ denote this error for state factor $a\in\{0,1\}$, query factor $b\in\{0,1\}$, model seed $s$, and test case $g$.
Tables~\ref{tab:dual-path} and~\ref{tab:nurbs-temporal-information} weight model seeds and test cases (Reynolds trajectories or geometries) equally, whereas Tables~\ref{tab:flowbench-periodic} and~\ref{tab:128inc} use the primary frame-equal performance metric.
For the ten-seed NURBS dual-path model, the same predictions give $0.07790$ under geometry-equal weighting and $0.07947$ under frame-equal weighting (Table~\ref{tab:ten-seed-aggregation}).
The external comparisons and temporal-information controls use separately trained seeds 123/456/789; their NURBS M4 reference gives $0.07612$ geometry-equal and $0.07774$ frame-equal error.
Suppressing the seed/case indices, the factorial contrasts are
\begin{align}
 \Delta_{\mathrm S}&=\tfrac12\!\left[(e_{00}-e_{10})+(e_{01}-e_{11})\right], &
 \Delta_{\mathrm Q}&=\tfrac12\!\left[(e_{00}-e_{01})+(e_{10}-e_{11})\right],\\
 \Delta_{\mathrm S\mid Q}&=e_{01}-e_{11}, &
 \Delta_{\mathrm Q\mid S}&=e_{10}-e_{11},\\
 I&=e_{10}+e_{01}-e_{00}-e_{11}. &&
 \label{eq:factorial-estimands}
\end{align}
Positive $\Delta$ denotes error reduction and positive $I$ denotes super-additivity.
Point estimates average each contrast over all seed/case pairs; table standard deviations are sample standard deviations of the case-equal seed means.
For each of 100,000 bootstrap draws, model-seed indices and test-case indices are independently sampled with replacement; the same sampled indices are applied to all four model cells before computing the paired estimand.
The reported 95\% interval is the 2.5--97.5 percentile range, computed separately for each contrast without multiple-comparison adjustment.
The ten-seed study resamples ten model seeds and respectively 11, 84, 83, or 53 cases; bootstrap RNG seeds are 20260909--20260912 in cylinder/NURBS/Harmonics/Skeleton order, with batches of 2,000 draws.
We report each seed's effect and the number of seeds with positive effects.
The resulting empirical intervals quantify variation across retraining seeds and the finite test-case groups represented by each benchmark.
Primary analyses use crossed estimates; group-only intervals are reported for secondary analyses.

\FloatBarrier
\section{Implementation Details}
\label{app:implementation}
\subsection{State and query paths}
The recurrent Gaussian models use 64 primitives with sensor and primitive widths of 96, one four-head primitive self-attention layer, one four-head sensor cross-attention layer, and three-layer MLPs for propagation and assimilation.
The continuous decoder uses six-band Fourier coordinate features and a four-layer primitive-plus-residual readout (hidden width 192 on $128_{\mathrm{inc}}$ and 160 on FlowBench).
For numerical stability, Gaussian support $\phi_k(x)$ is evaluated using $(x-\mu_{tk})\oslash(\sigma_{tk}+10^{-6})$, with the offset added to each scale component.
The query path has width 96, one four-head self-attention layer, four-head query cross-attention, and a zero-initialized additive output projection.
The state is trained for 30 epochs; the selected seed-matched checkpoint is then frozen while the query path is trained for 15 epochs.
Matched state-only and external learned controls use 45 total epochs.
AdamW uses weight decay $10^{-4}$ and gradient-norm clipping at 1.0; $128_{\mathrm{inc}}$ uses batch size 16 and learning rate $3\times10^{-4}$ (query-stage rate $5\times10^{-4}$), while FlowBench uses batch size 4 and learning rate $5\times10^{-4}$.
The cylinder model uses $[\sigma_{\min},\sigma_{\max}]=[0.015,0.28]$ and $\rho_\mu=0.04$; FlowBench uses $[0.01,0.35]$ and $\rho_\mu=0.03$.
FlowBench encodes SDF, fluid fraction, and SDF gradients with a width-24 convolutional geometry encoder and a 64-dimensional global code; the fixed-cylinder task omits this branch.
The snapshot encoder concatenates raw coordinates in $[0,1]^2$, normalized UVP measurements, and local geometry features, applies a three-layer MLP, and then one four-head sensor self-attention layer.
It retains one token per sensor; mean pooling followed by a context MLP and primitive head initializes the Gaussian state from the first snapshot.
Fourier features encode query coordinates in the field decoder and query-correction branch, not coordinates in the snapshot encoder.
In the primary experiments, the global geometry code, where available, conditions the state and readout modules; Reynolds-number conditioning is used only in the geometry-OOD setting.
In the primary target-time windows, the query branch embeds relative offsets $\delta_\tau=(\tau-t)/\max\{M-1,1\}$ in sampled-observation indices, giving $[-1,-2/3,-1/3,0]$ for M4 and zero for M1. The projected sensor tokens and lag embeddings are added, layer-normalized, and passed through token self-attention before query cross-attention.

\paragraph{Training objectives.}
All losses use channel-normalized fields, with $\ell$ denoting MSE over sampled fluid queries and channels.
On $128_{\mathrm{inc}}$, the first five Base epochs train the scaffold alone using $\ell(q_G,q_t)$, with residual decoding disabled; epochs 6--30 minimize $\ell(\hat q_t^b,q_t)+0.1\ell(q_G,q_t)$.
On periodic FlowBench, recurrent Base training enables residual decoding from the first epoch and uses $\lambda_G=0$, minimizing $\ell(\hat q_t^b,q_t)$.
After selecting the Base checkpoint by validation, the query stage freezes the Base and shared sensor encoder and minimizes $\ell(\hat q_t^b+\Delta q_t,q_t)$ for 15 epochs. The scaffold term retained in the cylinder training implementation is constant with respect to query parameters and does not affect this optimization.
State-only continuation instead updates Base parameters for 15 more epochs using the corresponding Base objective.

\begin{table}[!htbp]
\centering
\small
\caption{\textbf{Architecture and training configuration of the recurrent Gaussian models.} State/query controls use these settings with the modifications specified in their experimental protocols.}
\label{tab:implementation-contract}
\setlength{\tabcolsep}{5pt}
\begin{tabular}{@{}p{4.0cm}p{9.1cm}@{}}
\toprule
Component & Configuration \\
\midrule
Observation window & 16 surface-adjacent sensors, four ordered snapshots, normalized UVP values and coordinates \\
Recurrent state & 64 anisotropic Gaussian primitives; 96-dimensional sensor and primitive features \\
Continuous readout & Fourier coordinate features with Gaussian primitive scaffold plus learned residual \\
Query correction & Width 96; one four-head token self-attention layer; four-head query cross-attention; additive zero-initialized output \\
Spatial supervision & 4,096 sampled fluid coordinates per training field; channel-balanced UVP loss \\
Optimization & AdamW, weight decay $10^{-4}$, gradient-norm clipping at 1.0; batch/LR: 16/$3\times10^{-4}$ on $128_{\mathrm{inc}}$, 4/$5\times10^{-4}$ on FlowBench \\
Staged schedule & 30 state-model epochs, then 15 epochs for the correction path with the selected state checkpoint frozen \\
\bottomrule
\end{tabular}
\end{table}

\subsection{Window-level computation}
Table~\ref{tab:window-algorithm} makes the information flow explicit for one M4 reconstruction window.
The query correction is computed only after the final posterior state has been formed and is never written back to recurrence.
Each window starts from initialization, including overlapping windows.

\begin{table}[!htbp]
\centering
\small
\caption{\textbf{Window-level GaussAssim computation.} The state path changes the posterior used by later lags; the query path changes only the requested field values.}
\label{tab:window-algorithm}
\setlength{\tabcolsep}{5pt}
\begin{tabular}{@{}r>{\raggedright\arraybackslash}p{12.6cm}@{}}
\toprule
Step & Operation \\
\midrule
1 & Encode the ordered observations $O_{t-M+1:t}$ into per-sensor, per-lag tokens and retain the complete token bank $H_O$. \\
2 & Initialize the Gaussian posterior $Z_{t-M+1}^{+}$ from the first sparse snapshot. \\
3 & For each later lag $\tau$, propagate $Z_{\tau-1}^{+}$ to a prior $Z_\tau^{-}$ and assimilate $O_\tau$ to obtain $Z_\tau^{+}$. \\
4 & Decode the final posterior $Z_t^{+}$ at all requested coordinates to produce the base field $\hat q_t^b(x)$. \\
5 & Retrieve a coordinate-specific residual from $H_O$ and return $\hat q_t(x)=\hat q_t^b(x)+\Delta q_t(x)$. \\
\bottomrule
\end{tabular}
\end{table}

Writing one packed primitive as $s_k=[\mu_k,\sigma_k,a_k,w_k,h_k]$, both propagation and assimilation apply the following bounded attribute map to their predicted residuals:
\begin{align}
 \mu'_k &= \operatorname{clip}_{[0,1]^2}\!\left(\mu_k+\rho_\mu\tanh\delta_{\mu,k}\right),
 &\sigma'_k &= \operatorname{clip}_{[\sigma_{\min},\sigma_{\max}]^2}\!\left(\sigma_k\odot e^{0.08\tanh\delta_{\sigma,k}}\right),\\
 a'_k &= a_k+0.15\tanh\delta_{a,k},
 &w'_k &= \operatorname{clip}_{[10^{-4},1]}\!\left(w_k+0.08\tanh\delta_{w,k}\right),\\
 h'_k &= \operatorname{LN}\!\left(h_k+0.20\tanh\delta_{h,k}\right). &&
 \label{eq:bounded-state-update}
\end{align}
Here $\rho_\mu$ is the configured maximum center step and can be attenuated for sensor assimilation.
Propagation and assimilation predict separate residuals from the packed state, global conditioning, and, when enabled, geometry sampled at the current centers.

For the ten-seed factorial, the first sparse snapshot initializes all cells.
The state factor controls assimilation after propagation at the remaining lags; the query factor enables direct token correction at readout.
For each seed, cells 00/01 share one validation-selected Base30 checkpoint, and cells 10/11 share another.
Query-on freezes the Base and optimizes correction; query-off starts from those same Base weights and optimizes the Base, each for 15 further epochs.
Checkpoint selection uses validation only within the second stage; all 160 training runs finish before full-interval test evaluation.
Cylinder continuation uses learning rate $3\times10^{-4}$ and correction $5\times10^{-4}$; both FlowBench branches use $5\times10^{-4}$.
Query-off starts with a fresh AdamW optimizer; cylinder query-on also resets its optimizer at the stage boundary, while FlowBench query-on retains its optimizer and freezes Base parameters.
Thus 45 training epochs are matched, not computational cost, wall time, or parameter-update trajectories.

\FloatBarrier
\section{Baseline Implementations}
\label{app:baselines}
\paragraph{Gaussian controls introduced in this work.}
\emph{Current-frame encoding} uses only the target-time sensor snapshot: a pointwise MLP and sensor self-attention produce a pooled context, from which a primitive head generates a Gaussian field for coordinate-conditioned decoding.
\emph{Joint-window encoding} processes all sensor--lag tokens, including coordinates, measurements, and lag offsets, with an MLP and two Transformer layers; mean pooling and a context MLP supply its primitive head.
Both use the Gaussian field decoder and the configured geometry and global conditioning features.
Neither propagates a Gaussian state between observations; \emph{Recurrent assimilation} instead alternates propagation and observation updates within the window, without query correction.
All three decode from their Gaussian field without the direct observation-token readout used by \method{}.
These comparisons distinguish current-frame encoding, joint-history encoding, and recurrent assimilation, with differences in both temporal input use and architecture.

\paragraph{Implementation provenance.}
PySHRED and Senseiver in the cylinder comparison use released implementations with task adaptation to the fixed S16/M4 UVP protocol.
PySHRED uses the released LSTM, MLP, and SHRED classes~\citep{ye2025pyshred}: each lag supplies 48 sensor values, the decoder predicts 128 POD coefficients, and the inverse POD map produces the dense field.
The POD basis, sensor scaling, and coefficient scaling are fitted on training trajectories only.
Both training and validation use mean squared error over the 128 standardized coefficients; the checkpoint with the lowest validation coefficient MSE is retained.
After inverse scaling and POD reconstruction, the same field-space test metrics as for the other methods are computed.
Senseiver retains its pinned official Encoder and Decoder~\citep{santos2023senseiver}; the adapter concatenates UVP values with Fourier features of sensor coordinates and lag, flattens the 64 sensor--lag tokens, and queries the decoder at target-time coordinates.
It adds no geometry or Reynolds-number conditioning on the fixed cylinder.

\paragraph{Cylinder configurations and selection.}
The cylinder adapters use fixed configurations across seeds 123/456/789.
Senseiver uses 256 latent slots of width 152; PySHRED uses a two-layer LSTM of width 128 and an MLP with hidden widths 350/400.
Both train for 45 epochs with batch size 16 and AdamW weight decay $10^{-4}$; the learning rates are $3\times10^{-4}$ for Senseiver and $10^{-3}$ for PySHRED.
Checkpoint selection uses 32 validation samples from each of the ten validation trajectories.
Senseiver minimizes the trajectory-equal mean of sampled-query normalized relative error, selecting epochs 35/42/43 with validation errors 0.05411/0.05372/0.05395.
PySHRED minimizes standardized-coefficient MSE, selecting epochs 40/38/38 with values 0.06391/0.06096/0.06339.
These validation values use different objectives; the external comparison uses the common field-space test metric after restoring each selected checkpoint.
The architectures and training settings are fixed before their formal runs, and held-out test results are not used for configuration or checkpoint selection.

\paragraph{Sparse-input task adaptations.}
FieldFormer, S-NOT, FLRONet, and \method{} were allocated the same final training budget and hyperparameter-search budget. Configuration and checkpoint selection use validation data. The final FlowBench settings use a 45-epoch budget, batch size four, learning rate $5\times10^{-4}$, and weight decay $10^{-4}$; task-specific architectures remain as described below.
The FieldFormer, S-NOT, and FLRONet comparisons use architecture-inspired local controls for sparse-observation reconstruction.
These use sensor-token self-attention with query cross-attention for FieldFormer~\citep{bhardwaj2025fieldformer}, recurrent encoding of pooled sensor features for S-NOT~\citep{liu2026snot}, and an observation branch with a coordinate trunk for FLRONet~\citep{dang2024flronet}.
The FlowBench Senseiver~\citep{santos2023senseiver} uses learned latent slots, sensor-to-latent cross-attention, latent self-attention, and query-to-latent decoding; the cylinder comparison instead uses the released implementation described above.
All four use S16/M4 observations and the common data splits and field-space evaluation defined in Appendix~\ref{app:protocols}.
For variable geometries, these controls receive the shared local geometry features and global geometry code through their input and query interfaces.

\paragraph{Raster and recurrent controls.}
VoronoiCNN~\citep{fukami2021voronoi} fills a raster from the nearest current-frame sensor, appends sensor distance and coordinate channels, and predicts a field with a convolutional network.
ConvLSTM~\citep{shi2015convlstm} instead scatters each snapshot to a value raster with an occupancy channel, updates a recurrent grid state, and uses a convolutional readout.
Both append geometry grids where configured and bilinearly sample their predicted rasters at query coordinates.
They are protocol-matched local implementations.
STRIDE~\citep{tong2026stride} is discussed as related work but is not evaluated.

\FloatBarrier
\section{Additional Dual-Path Evidence}
\label{app:additional-evidence}
\subsection{Architectural and temporal controls}
\label{app:architectural-temporal}
The supplementary architectural and query-history controls below use the 220-field cylinder evaluation and three seeds (123/456/789).
Base continuation compares further state optimization with query-path training from the same seed-matched, validation-selected Base after the 30-epoch first stage.
It updates all Base parameters for 15 epochs with a fresh AdamW optimizer at the Base learning rate, selecting the checkpoint by validation error within this stage.
This control shares its architecture with the recurrent-assimilation model in Table~\ref{tab:128inc-robustness}, which is trained continuously for 45 epochs.
The query-MLP control adds 218,595 parameters, six fewer than the query path, and receives only the query coordinate and Base prediction.
Pooled history receives the same M4 observations, averages sensor features, and uses a GRU to form one global summary; it has 1.18M parameters, 0.10M fewer than the full query path.
It changes both the encoder and readout, whereas the matched shared-summary experiment in Appendix~\ref{app:readout-attribution} retains Q's token-encoding architecture.
Joint-window + query (Window+Q in Table~\ref{tab:evidence-per-re}) uses the same correction module and 30+15 staged schedule on the joint-window encoding backbone.
\begin{table}[!htbp]
\centering
\small
\caption{Matched $128_{\mathrm{inc}}$ controls under a shared S16/M4 split, query budget, and seeds. $\Delta$ is control minus dual path after held-out-Re aggregation. Query MLP is parameter-matched; $^{\dagger}$pooled history has 1.18M parameters versus 1.28M for the full model.}
\label{tab:evidence-controls}
\setlength{\tabcolsep}{3.3pt}
\begin{tabular}{lrrrr}
\toprule
Control & Joint $\nrelLtwo$ & Params. & $\Delta$ [95\% interval] & Dual path wins \\
\midrule
Base continuation & 0.0231 $\pm$ 0.0032 & 1.06M & 0.0029 [0.0015, 0.0038] & 10/11 \\
Base + query MLP (no history) & 0.0220 $\pm$ 0.0021 & 1.28M & 0.0018 [0.0011, 0.0027] & 11/11 \\
Base + pooled M4 tokens$^{\dagger}$ & 0.0218 $\pm$ 0.0021 & 1.18M & 0.0016 [0.0013, 0.0018] & 11/11 \\
Joint-window + query & 0.0238 $\pm$ 0.0019 & 1.25M & 0.0036 [0.0016, 0.0070] & 11/11 \\
Dual path, M1 query input & 0.0204 $\pm$ 0.0023 & 1.28M & 0.0002 [-0.0001, 0.0004] & 8/11 \\
Dual path, wrong-lag query input & 0.0204 $\pm$ 0.0025 & 1.28M & 0.0002 [0.0001, 0.0003] & 10/11 \\
Dual path, repeated-current input & 0.0203 $\pm$ 0.0022 & 1.28M & 0.0001 [-0.0001, 0.0002] & 9/11 \\
\textsc{GaussAssim} & \textbf{0.0202 $\pm$ 0.0026} & 1.28M & reference & -- \\
\bottomrule
\end{tabular}
\end{table}

On $128_{\mathrm{inc}}$, M1, wrong-lag, and repeated-current controls change only the direct query-path input while keeping the M4 state path unchanged.
Wrong-lag keeps lag positions fixed while assigning each past sensor-value frame to an incorrect lag, leaving the current frame untouched.
Repeated-current preserves 64 tokens but copies the current 16-sensor snapshot into all four lag positions.
Tables~\ref{tab:evidence-channels} and~\ref{tab:evidence-per-re} report channel and held-out-Re decompositions.
\begin{table}[!htbp]
\centering
\small
\caption{Per-channel errors for matched $128_{\mathrm{inc}}$ controls. Joint error is a concatenated normalized norm.}
\label{tab:evidence-channels}
\begin{tabular}{lrrrr}
\toprule
Control & Joint & $u$ & $v$ & $p$ \\
\midrule
Base continuation & 0.0231 & 0.0229 & 0.0295 & 0.0195 \\
Base + query MLP (no history) & 0.0220 & 0.0220 & 0.0282 & 0.0188 \\
Base + pooled M4 tokens & 0.0218 & 0.0224 & 0.0273 & 0.0183 \\
Joint-window + query & 0.0238 & 0.0239 & 0.0309 & 0.0201 \\
Dual path, M1 query input & 0.0204 & 0.0208 & 0.0257 & 0.0172 \\
Dual path, wrong-lag query input & 0.0204 & 0.0209 & 0.0257 & 0.0172 \\
Dual path, repeated-current input & 0.0203 & 0.0208 & 0.0256 & 0.0170 \\
\textsc{GaussAssim} & 0.0202 & 0.0208 & 0.0255 & 0.0169 \\
\bottomrule
\end{tabular}
\end{table}
\begin{table}[!htbp]
\centering
\small
\caption{Per-trajectory error for ACDM \textit{Inc} controls over 20 fields and three seeds. Index $i$ maps to $Re=100+10i$.}
\label{tab:evidence-per-re}
\setlength{\tabcolsep}{2.6pt}
\begin{tabular}{rrrrrrrrrr}
\toprule
Index & $Re$ & Cont. & Q-MLP & Pool & Window+Q & M1 & Wrong lag & Repeat & Dual \\
\midrule
0 & 100 & 0.0253 & 0.0262 & 0.0239 & 0.0237 & 0.0226 & 0.0217 & 0.0223 & \textbf{0.0217} \\
9 & 190 & 0.0210 & 0.0189 & 0.0189 & 0.0200 & 0.0176 & 0.0173 & 0.0173 & \textbf{0.0172} \\
18 & 280 & 0.0189 & 0.0159 & 0.0166 & 0.0192 & 0.0151 & 0.0152 & 0.0150 & \textbf{0.0148} \\
27 & 370 & 0.0171 & 0.0139 & 0.0151 & 0.0170 & 0.0138 & 0.0139 & 0.0135 & \textbf{0.0135} \\
36 & 460 & 0.0170 & 0.0136 & 0.0147 & 0.0140 & 0.0134 & 0.0135 & 0.0133 & \textbf{0.0131} \\
45 & 550 & 0.0157 & 0.0139 & 0.0146 & 0.0137 & 0.0132 & 0.0133 & 0.0131 & \textbf{0.0129} \\
54 & 640 & 0.0154 & 0.0129 & 0.0139 & 0.0138 & 0.0127 & 0.0124 & 0.0126 & \textbf{0.0123} \\
63 & 730 & 0.0160 & 0.0139 & 0.0147 & 0.0147 & 0.0131 & 0.0130 & 0.0132 & \textbf{0.0129} \\
72 & 820 & 0.0206 & 0.0194 & 0.0180 & 0.0179 & 0.0158 & 0.0164 & \textbf{0.0158} & 0.0161 \\
81 & 910 & 0.0199 & 0.0187 & 0.0176 & 0.0177 & \textbf{0.0160} & 0.0161 & 0.0161 & 0.0161 \\
90 & 1000 & \textbf{0.0675} & 0.0749 & 0.0716 & 0.0905 & 0.0706 & 0.0716 & 0.0707 & 0.0714 \\
\bottomrule
\end{tabular}
\end{table}

\FloatBarrier
\subsection{Ten-seed factorial results}
\label{app:ten-seed}
The two factors are repeated assimilation ($a$) and query correction ($b$); every cell initializes from the first snapshot.
The four settings use seeds 1--10 and the complete test intervals listed in Table~\ref{tab:dual-path}.
Tables below give all seed-level errors, conditional effects, average main effects, and interactions under equal-case weighting, followed by both aggregation schemes for the same predictions.
The positive count $n_+$ counts training seeds with positive mean effects; it is not an additional independence assumption or significance test.
On ACDM \textit{Inc}, the interval for the state effect includes zero without query correction, whereas the interval for its conditional effect with query correction excludes zero.
Interaction intervals are negative for NURBS and Skeleton and cross zero for ACDM \textit{Inc} and Harmonics; conditional value does not imply super-additivity.
\begin{table}[H]
\centering
\small
\caption{\textbf{ACDM \textit{Inc}: ten-seed factorial results.} Errors and effects weight cases equally. Positive effects indicate error reduction; positive $I$ indicates super-additivity. Intervals are pointwise crossed seed$\times$case 95\% bootstrap intervals, without multiplicity adjustment.}
\label{tab:dual-path-per-seed}
\setlength{\tabcolsep}{2.8pt}
\renewcommand{\arraystretch}{1.12}
\begin{tabular*}{\linewidth}{@{\extracolsep{\fill}}r*{9}{r}@{}}
\toprule
Seed & $E_{00}$ & $E_{01}$ & $E_{10}$ & $E_{11}$ & $\Delta_{\mathrm S\mid Q}$ & $\Delta_{\mathrm Q\mid S}$ & $\Delta_{\mathrm S}$ & $\Delta_{\mathrm Q}$ & $I$ \\
\midrule
1 & 0.0243 & 0.0199 & 0.0243 & 0.0200 & -0.0002 & 0.0043 & -0.0001 & 0.0044 & -0.0002 \\
2 & 0.0236 & 0.0199 & 0.0235 & 0.0230 & -0.0031 & 0.0005 & -0.0015 & 0.0021 & -0.0032 \\
3 & 0.0211 & 0.0199 & 0.0221 & 0.0186 & 0.0013 & 0.0034 & 0.0001 & 0.0023 & 0.0023 \\
4 & 0.0261 & 0.0247 & 0.0235 & 0.0197 & 0.0050 & 0.0037 & 0.0038 & 0.0026 & 0.0023 \\
5 & 0.0258 & 0.0215 & 0.0221 & 0.0183 & 0.0032 & 0.0038 & 0.0035 & 0.0040 & -0.0005 \\
6 & 0.0265 & 0.0212 & 0.0265 & 0.0185 & 0.0026 & 0.0079 & 0.0013 & 0.0066 & 0.0026 \\
7 & 0.0286 & 0.0255 & 0.0266 & 0.0231 & 0.0024 & 0.0035 & 0.0022 & 0.0033 & 0.0005 \\
8 & 0.0225 & 0.0188 & 0.0213 & 0.0179 & 0.0009 & 0.0034 & 0.0010 & 0.0035 & -0.0003 \\
9 & 0.0231 & 0.0199 & 0.0239 & 0.0203 & -0.0004 & 0.0036 & -0.0006 & 0.0034 & 0.0004 \\
10 & 0.0299 & 0.0247 & 0.0272 & 0.0208 & 0.0039 & 0.0064 & 0.0033 & 0.0058 & 0.0012 \\
\midrule
\multicolumn{5}{l}{Contrast} & \multicolumn{2}{r}{Mean} & \multicolumn{2}{r}{95\% interval} & $n_+$ \\
\midrule
\multicolumn{5}{l}{$\Delta_{\mathrm S\mid\neg Q}=E_{00}-E_{10}$} & \multicolumn{2}{r}{0.00105} & \multicolumn{2}{r}{[-0.00026, 0.00272]} & 8 \\
\multicolumn{5}{l}{$\Delta_{\mathrm S\mid Q}=E_{01}-E_{11}$} & \multicolumn{2}{r}{0.00156} & \multicolumn{2}{r}{[0.00010, 0.00452]} & 7 \\
\multicolumn{5}{l}{$\Delta_{\mathrm Q\mid\neg S}=E_{00}-E_{01}$} & \multicolumn{2}{r}{0.00355} & \multicolumn{2}{r}{[0.00045, 0.00533]} & 10 \\
\multicolumn{5}{l}{$\Delta_{\mathrm Q\mid S}=E_{10}-E_{11}$} & \multicolumn{2}{r}{0.00406} & \multicolumn{2}{r}{[0.00184, 0.00537]} & 10 \\
\multicolumn{5}{l}{Average state effect $\Delta_{\mathrm S}$} & \multicolumn{2}{r}{0.00131} & \multicolumn{2}{r}{[0.00007, 0.00353]} & 7 \\
\multicolumn{5}{l}{Average query effect $\Delta_{\mathrm Q}$} & \multicolumn{2}{r}{0.00381} & \multicolumn{2}{r}{[0.00130, 0.00523]} & 10 \\
\multicolumn{5}{l}{Interaction $I$} & \multicolumn{2}{r}{0.00051} & \multicolumn{2}{r}{[-0.00070, 0.00253]} & 6 \\
\bottomrule
\end{tabular*}
\end{table}
\begin{table}[H]
\centering
\small
\caption{\textbf{NURBS: ten-seed factorial results.} Errors and effects weight cases equally. Positive effects indicate error reduction; positive $I$ indicates super-additivity. Intervals are pointwise crossed seed$\times$case 95\% bootstrap intervals, without multiplicity adjustment.}
\label{tab:ten-seed-nurbs}
\setlength{\tabcolsep}{2.8pt}
\renewcommand{\arraystretch}{1.12}
\begin{tabular*}{\linewidth}{@{\extracolsep{\fill}}r*{9}{r}@{}}
\toprule
Seed & $E_{00}$ & $E_{01}$ & $E_{10}$ & $E_{11}$ & $\Delta_{\mathrm S\mid Q}$ & $\Delta_{\mathrm Q\mid S}$ & $\Delta_{\mathrm S}$ & $\Delta_{\mathrm Q}$ & $I$ \\
\midrule
1 & 0.1277 & 0.0854 & 0.0956 & 0.0747 & 0.0107 & 0.0209 & 0.0214 & 0.0316 & -0.0214 \\
2 & 0.1186 & 0.0912 & 0.1007 & 0.0895 & 0.0017 & 0.0112 & 0.0098 & 0.0193 & -0.0162 \\
3 & 0.1253 & 0.0856 & 0.0950 & 0.0757 & 0.0099 & 0.0194 & 0.0201 & 0.0295 & -0.0203 \\
4 & 0.1339 & 0.0900 & 0.1032 & 0.0757 & 0.0143 & 0.0275 & 0.0225 & 0.0357 & -0.0163 \\
5 & 0.1276 & 0.0893 & 0.0964 & 0.0791 & 0.0103 & 0.0173 & 0.0208 & 0.0278 & -0.0209 \\
6 & 0.1254 & 0.0903 & 0.0937 & 0.0752 & 0.0150 & 0.0184 & 0.0234 & 0.0268 & -0.0167 \\
7 & 0.1250 & 0.0893 & 0.0994 & 0.0766 & 0.0127 & 0.0228 & 0.0191 & 0.0292 & -0.0129 \\
8 & 0.1074 & 0.0853 & 0.0963 & 0.0772 & 0.0081 & 0.0191 & 0.0096 & 0.0206 & -0.0030 \\
9 & 0.1230 & 0.0884 & 0.1070 & 0.0806 & 0.0078 & 0.0264 & 0.0119 & 0.0305 & -0.0082 \\
10 & 0.1138 & 0.0840 & 0.1021 & 0.0748 & 0.0092 & 0.0273 & 0.0105 & 0.0285 & -0.0025 \\
\midrule
\multicolumn{5}{l}{Contrast} & \multicolumn{2}{r}{Mean} & \multicolumn{2}{r}{95\% interval} & $n_+$ \\
\midrule
\multicolumn{5}{l}{$\Delta_{\mathrm S\mid\neg Q}=E_{00}-E_{10}$} & \multicolumn{2}{r}{0.02382} & \multicolumn{2}{r}{[0.01685, 0.03115]} & 10 \\
\multicolumn{5}{l}{$\Delta_{\mathrm S\mid Q}=E_{01}-E_{11}$} & \multicolumn{2}{r}{0.00997} & \multicolumn{2}{r}{[0.00715, 0.01263]} & 10 \\
\multicolumn{5}{l}{$\Delta_{\mathrm Q\mid\neg S}=E_{00}-E_{01}$} & \multicolumn{2}{r}{0.03488} & \multicolumn{2}{r}{[0.02932, 0.04080]} & 10 \\
\multicolumn{5}{l}{$\Delta_{\mathrm Q\mid S}=E_{10}-E_{11}$} & \multicolumn{2}{r}{0.02104} & \multicolumn{2}{r}{[0.01703, 0.02504]} & 10 \\
\multicolumn{5}{l}{Average state effect $\Delta_{\mathrm S}$} & \multicolumn{2}{r}{0.01690} & \multicolumn{2}{r}{[0.01255, 0.02140]} & 10 \\
\multicolumn{5}{l}{Average query effect $\Delta_{\mathrm Q}$} & \multicolumn{2}{r}{0.02796} & \multicolumn{2}{r}{[0.02412, 0.03175]} & 10 \\
\multicolumn{5}{l}{Interaction $I$} & \multicolumn{2}{r}{-0.01384} & \multicolumn{2}{r}{[-0.02025, -0.00779]} & 0 \\
\bottomrule
\end{tabular*}
\end{table}
\begin{table}[H]
\centering
\small
\caption{\textbf{Harmonics: ten-seed factorial results.} Errors and effects weight cases equally. Positive effects indicate error reduction; positive $I$ indicates super-additivity. Intervals are pointwise crossed seed$\times$case 95\% bootstrap intervals, without multiplicity adjustment.}
\label{tab:ten-seed-harmonics}
\setlength{\tabcolsep}{2.8pt}
\renewcommand{\arraystretch}{1.12}
\begin{tabular*}{\linewidth}{@{\extracolsep{\fill}}r*{9}{r}@{}}
\toprule
Seed & $E_{00}$ & $E_{01}$ & $E_{10}$ & $E_{11}$ & $\Delta_{\mathrm S\mid Q}$ & $\Delta_{\mathrm Q\mid S}$ & $\Delta_{\mathrm S}$ & $\Delta_{\mathrm Q}$ & $I$ \\
\midrule
1 & 0.1289 & 0.0949 & 0.1255 & 0.0909 & 0.0040 & 0.0346 & 0.0037 & 0.0344 & 0.0006 \\
2 & 0.1413 & 0.1056 & 0.1101 & 0.0861 & 0.0196 & 0.0240 & 0.0253 & 0.0298 & -0.0116 \\
3 & 0.1318 & 0.1008 & 0.1156 & 0.0879 & 0.0129 & 0.0277 & 0.0146 & 0.0294 & -0.0033 \\
4 & 0.1380 & 0.1036 & 0.1142 & 0.0859 & 0.0177 & 0.0284 & 0.0208 & 0.0314 & -0.0060 \\
5 & 0.1304 & 0.0997 & 0.1278 & 0.0930 & 0.0067 & 0.0348 & 0.0046 & 0.0327 & 0.0041 \\
6 & 0.1318 & 0.0962 & 0.1087 & 0.0842 & 0.0120 & 0.0245 & 0.0175 & 0.0300 & -0.0111 \\
7 & 0.1267 & 0.0990 & 0.1206 & 0.0908 & 0.0082 & 0.0299 & 0.0071 & 0.0288 & 0.0021 \\
8 & 0.1313 & 0.0993 & 0.1087 & 0.0819 & 0.0174 & 0.0268 & 0.0200 & 0.0294 & -0.0052 \\
9 & 0.1451 & 0.1098 & 0.1204 & 0.0900 & 0.0198 & 0.0304 & 0.0222 & 0.0328 & -0.0049 \\
10 & 0.1311 & 0.0984 & 0.1060 & 0.0873 & 0.0110 & 0.0187 & 0.0181 & 0.0257 & -0.0140 \\
\midrule
\multicolumn{5}{l}{Contrast} & \multicolumn{2}{r}{Mean} & \multicolumn{2}{r}{95\% interval} & $n_+$ \\
\midrule
\multicolumn{5}{l}{$\Delta_{\mathrm S\mid\neg Q}=E_{00}-E_{10}$} & \multicolumn{2}{r}{0.01786} & \multicolumn{2}{r}{[0.01052, 0.02504]} & 10 \\
\multicolumn{5}{l}{$\Delta_{\mathrm S\mid Q}=E_{01}-E_{11}$} & \multicolumn{2}{r}{0.01293} & \multicolumn{2}{r}{[0.00928, 0.01674]} & 10 \\
\multicolumn{5}{l}{$\Delta_{\mathrm Q\mid\neg S}=E_{00}-E_{01}$} & \multicolumn{2}{r}{0.03291} & \multicolumn{2}{r}{[0.02902, 0.03691]} & 10 \\
\multicolumn{5}{l}{$\Delta_{\mathrm Q\mid S}=E_{10}-E_{11}$} & \multicolumn{2}{r}{0.02797} & \multicolumn{2}{r}{[0.02370, 0.03221]} & 10 \\
\multicolumn{5}{l}{Average state effect $\Delta_{\mathrm S}$} & \multicolumn{2}{r}{0.01540} & \multicolumn{2}{r}{[0.01021, 0.02047]} & 10 \\
\multicolumn{5}{l}{Average query effect $\Delta_{\mathrm Q}$} & \multicolumn{2}{r}{0.03044} & \multicolumn{2}{r}{[0.02737, 0.03358]} & 10 \\
\multicolumn{5}{l}{Interaction $I$} & \multicolumn{2}{r}{-0.00493} & \multicolumn{2}{r}{[-0.01035, 0.00034]} & 3 \\
\bottomrule
\end{tabular*}
\end{table}
\begin{table}[H]
\centering
\small
\caption{\textbf{Skeleton: ten-seed factorial results.} Errors and effects weight cases equally. Positive effects indicate error reduction; positive $I$ indicates super-additivity. Intervals are pointwise crossed seed$\times$case 95\% bootstrap intervals, without multiplicity adjustment.}
\label{tab:ten-seed-skelenton}
\setlength{\tabcolsep}{2.8pt}
\renewcommand{\arraystretch}{1.12}
\begin{tabular*}{\linewidth}{@{\extracolsep{\fill}}r*{9}{r}@{}}
\toprule
Seed & $E_{00}$ & $E_{01}$ & $E_{10}$ & $E_{11}$ & $\Delta_{\mathrm S\mid Q}$ & $\Delta_{\mathrm Q\mid S}$ & $\Delta_{\mathrm S}$ & $\Delta_{\mathrm Q}$ & $I$ \\
\midrule
1 & 0.1392 & 0.1037 & 0.1306 & 0.0995 & 0.0042 & 0.0310 & 0.0064 & 0.0332 & -0.0044 \\
2 & 0.1483 & 0.1040 & 0.1115 & 0.0862 & 0.0178 & 0.0253 & 0.0273 & 0.0348 & -0.0190 \\
3 & 0.1504 & 0.1051 & 0.1209 & 0.0929 & 0.0123 & 0.0281 & 0.0209 & 0.0367 & -0.0172 \\
4 & 0.1477 & 0.1140 & 0.1217 & 0.0890 & 0.0251 & 0.0328 & 0.0255 & 0.0332 & -0.0009 \\
5 & 0.1554 & 0.1050 & 0.1085 & 0.0874 & 0.0176 & 0.0211 & 0.0323 & 0.0357 & -0.0294 \\
6 & 0.1499 & 0.1006 & 0.1217 & 0.0888 & 0.0118 & 0.0329 & 0.0200 & 0.0411 & -0.0164 \\
7 & 0.1429 & 0.1110 & 0.1210 & 0.0945 & 0.0165 & 0.0265 & 0.0192 & 0.0291 & -0.0053 \\
8 & 0.1534 & 0.1052 & 0.1193 & 0.0857 & 0.0195 & 0.0336 & 0.0268 & 0.0409 & -0.0146 \\
9 & 0.1492 & 0.1054 & 0.1092 & 0.0831 & 0.0223 & 0.0261 & 0.0312 & 0.0350 & -0.0177 \\
10 & 0.1433 & 0.1090 & 0.1122 & 0.0877 & 0.0213 & 0.0245 & 0.0262 & 0.0293 & -0.0098 \\
\midrule
\multicolumn{5}{l}{Contrast} & \multicolumn{2}{r}{Mean} & \multicolumn{2}{r}{95\% interval} & $n_+$ \\
\midrule
\multicolumn{5}{l}{$\Delta_{\mathrm S\mid\neg Q}=E_{00}-E_{10}$} & \multicolumn{2}{r}{0.03031} & \multicolumn{2}{r}{[0.02121, 0.03999]} & 10 \\
\multicolumn{5}{l}{$\Delta_{\mathrm S\mid Q}=E_{01}-E_{11}$} & \multicolumn{2}{r}{0.01684} & \multicolumn{2}{r}{[0.01212, 0.02114]} & 10 \\
\multicolumn{5}{l}{$\Delta_{\mathrm Q\mid\neg S}=E_{00}-E_{01}$} & \multicolumn{2}{r}{0.04164} & \multicolumn{2}{r}{[0.03466, 0.04916]} & 10 \\
\multicolumn{5}{l}{$\Delta_{\mathrm Q\mid S}=E_{10}-E_{11}$} & \multicolumn{2}{r}{0.02817} & \multicolumn{2}{r}{[0.02360, 0.03339]} & 10 \\
\multicolumn{5}{l}{Average state effect $\Delta_{\mathrm S}$} & \multicolumn{2}{r}{0.02358} & \multicolumn{2}{r}{[0.01732, 0.02959]} & 10 \\
\multicolumn{5}{l}{Average query effect $\Delta_{\mathrm Q}$} & \multicolumn{2}{r}{0.03491} & \multicolumn{2}{r}{[0.03043, 0.03963]} & 10 \\
\multicolumn{5}{l}{Interaction $I$} & \multicolumn{2}{r}{-0.01347} & \multicolumn{2}{r}{[-0.02200, -0.00554]} & 0 \\
\bottomrule
\end{tabular*}
\end{table}
\begin{table}[H]
\centering
\small
\caption{\textbf{Aggregation in the ten-seed study.} Both columns summarize the same predictions, using either equal frame or equal case weights. SD is computed across seed means. External comparisons and temporal controls are separate three-seed experiments.}
\label{tab:ten-seed-aggregation}
\begin{tabular}{@{}llrr@{}}
\toprule
Setting & Cell $(a,b)$ & Frame-equal mean $\pm$ SD & Case-equal mean $\pm$ SD \\
\midrule
ACDM \textit{Inc} & (0,0) & 0.0251 $\pm$ 0.0028 & 0.0251 $\pm$ 0.0028 \\
 & (0,1) & 0.0216 $\pm$ 0.0025 & 0.0216 $\pm$ 0.0025 \\
 & (1,0) & 0.0241 $\pm$ 0.0021 & 0.0241 $\pm$ 0.0021 \\
 & (1,1) & 0.0200 $\pm$ 0.0018 & 0.0200 $\pm$ 0.0018 \\
\midrule
NURBS & (0,0) & 0.1242 $\pm$ 0.0060 & 0.1228 $\pm$ 0.0076 \\
 & (0,1) & 0.0892 $\pm$ 0.0020 & 0.0879 $\pm$ 0.0025 \\
 & (1,0) & 0.1026 $\pm$ 0.0047 & 0.0989 $\pm$ 0.0043 \\
 & (1,1) & 0.0795 $\pm$ 0.0046 & 0.0779 $\pm$ 0.0045 \\
\midrule
Harmonics & (0,0) & 0.1374 $\pm$ 0.0055 & 0.1336 $\pm$ 0.0059 \\
 & (0,1) & 0.1021 $\pm$ 0.0048 & 0.1007 $\pm$ 0.0045 \\
 & (1,0) & 0.1185 $\pm$ 0.0074 & 0.1158 $\pm$ 0.0076 \\
 & (1,1) & 0.0884 $\pm$ 0.0033 & 0.0878 $\pm$ 0.0034 \\
\midrule
Skeleton & (0,0) & 0.1472 $\pm$ 0.0041 & 0.1480 $\pm$ 0.0050 \\
 & (0,1) & 0.1066 $\pm$ 0.0038 & 0.1063 $\pm$ 0.0039 \\
 & (1,0) & 0.1188 $\pm$ 0.0065 & 0.1177 $\pm$ 0.0071 \\
 & (1,1) & 0.0895 $\pm$ 0.0041 & 0.0895 $\pm$ 0.0049 \\
\bottomrule
\end{tabular}
\end{table}

\FloatBarrier
\subsection{Matched readout attribution}
\label{app:readout-attribution}

\paragraph{Question and common prediction.}
This experiment tests whether the query coordinate should influence observation aggregation as well as final decoding.
Each model reconstructs the normalized velocity--pressure field $q_t=(u_t,v_t,p_t)$ from $S=16$ near-body probes over $M=4$ snapshots, including the target time.
The NURBS setting uses fixed geometry-specific probes and time-held-out intervals of screened periodic FlowBench trajectories; ACDM \textit{Inc} uses fixed cylinder probes and 11 held-out Reynolds trajectories.
For each training seed, a 64-primitive recurrent Gaussian model assimilates the window and supplies the same frozen state and uncorrected prediction $b(x)$ to all readout alternatives.
B0 denotes this prediction alone, before any correction.
Its parameters and buffers remain fixed, and the Base stays in evaluation mode while each readout is trained.

\paragraph{Three readout alternatives.}
Let $H\in\mathbb R^{64\times96}$ be the encoded sensor--lag tokens, formed from normalized measurements, sensor coordinates, lag embeddings, and available geometry information using one self-attention layer.
Write $r_x=P_q(\gamma(x),g(x),\zeta)$ for the width-96 query feature, where $\gamma$ is the six-band Fourier coordinate encoding, $g(x)$ contains local geometry features, and $\zeta$ contains global geometry or other configured conditioning.
The fixed-cylinder model omits geometry features.
With attention $A$, layer normalization $L$, and residual decoder $C$, the observation-based readouts are
\begin{align}
 \hat q^{\mathrm Q}(x)&=b(x)+C_{\mathrm Q}\!\left(L_{\mathrm Q}\!\left(r_x+A_{\mathrm Q}(r_x,H,H)\right),b(x)\right),\\
 \hat q^{\mathrm S}(x)&=b(x)+C_{\mathrm S}\!\left(L_{\mathrm S}\!\left(r_x+A_{\mathrm S}(a,H,H)\right),b(x)\right).
 \label{eq:readout-controls}
\end{align}
Here $a\in\mathbb R^{96}$ is one learned query vector shared by all requested coordinates.
S therefore forms a single observation summary per window, then combines it with each coordinate's $r_x$ and Base prediction.
Both Q and S can represent spatially varying corrections; only Q's aggregation weights depend on the requested coordinate.
Their token encoders, attention projections, query projections, normalization, and residual decoders have identical architectures and corresponding initial values, but are trained separately.
S adds only the 96 parameters in $a$.
Control N instead uses
\begin{equation}
 \hat q^{\mathrm N}(x)=b(x)+C_{\mathrm N}\!\left(\gamma(x),g(x),\zeta,b(x)\right),
\end{equation}
using a five-layer MLP with four hidden layers, width 245 on NURBS and 252 on ACDM \textit{Inc}.
It accesses observations only through $b(x)$, not through tokens or a separate summary.
All three heads use an additive, zero-initialized output, so training starts from B0.

\paragraph{Capacity and optimization.}
Effective trainable head sizes for N/S/Q are 205,558/206,019/205,923 on NURBS and 199,587/199,491/199,395 on ACDM \textit{Inc}; unused output branches are excluded.
The common frozen Bases contain 1,362,307 and 1,062,035 parameters, respectively.
Seeds 1, 2, and 3 each start from the corresponding validation-selected 30-epoch Base and freshly initialize all heads, including Q.
Each head trains for 15 epochs with a fresh AdamW optimizer, learning rate $5\times10^{-4}$, weight decay $10^{-4}$, gradient clipping at 1.0, and 4,096 fluid queries per training example.
Batch sizes are 4 on NURBS and 16 on ACDM \textit{Inc}.
Training batches and query samples are paired by seed and epoch across heads.
The loss is MSE over training-normalized UVP; the cylinder primitive regularizer is constant with respect to the readout parameters.
The checkpoint minimizing validation error is selected, retaining the earliest in a tie.
Validation uses two fields per NURBS trajectory and 32 per cylinder trajectory; test evaluation follows completion of all 18 readout trainings.

\paragraph{Evaluation and inference.}
All alternatives score the same 1,816 NURBS fields (84 geometries) or 6,039 cylinder fields (11 Reynolds cases) per seed.
For each field, error is the joint normalized relative norm
$\|\operatorname{vec}(\tilde{\hat q}-\tilde q)\|_2/\max\{\|\operatorname{vec}(\tilde q)\|_2,10^{-8}\}$ over valid fluid cells and all three channels, using training-only normalization.
Let $e_{hsg}$ be the mean field error for head $h$, seed $s$, and case $g$.
The reported error is $(3G)^{-1}\sum_{s,g}e_{hsg}$, with sample SD across the three case-equal seed means.
For $h\in\{\mathrm S,\mathrm N,\mathrm{B0}\}$, the paired gain is $\Delta_{h-\mathrm Q}=(3G)^{-1}\sum_{s,g}(e_{hsg}-e_{\mathrm Qsg})$.
This three-seed comparison uses the 30-epoch B0 and separately trained N/S/Q heads; these heads are distinct from those in the capacity-controlled factorial extension (Table~\ref{tab:tokenfree-factorial}). The external comparisons, temporal controls, and ten-seed factorial each use their respective training and evaluation protocols.

For each of 100,000 crossed bootstrap draws, three seed indices and $G$ case indices are independently sampled with replacement and shared across all heads.
The two prespecified primary comparisons are $\Delta_{\mathrm S-\mathrm Q}$ on NURBS and ACDM \textit{Inc}.
Their 1.25th--98.75th percentile intervals apply the Bonferroni adjustment for these two tests (97.5\% marginal intervals for a nominal 95\% family-level criterion).
Secondary $\mathrm N-\mathrm Q$ and $\mathrm{B0}-\mathrm Q$ contrasts use unadjusted 2.5th--97.5th percentile intervals.
The bootstrap uses batches of 2,000 and RNG seeds 2026091902/2026091901 for NURBS/ACDM.
Positive-case counts and case medians use $\bar\Delta_g=3^{-1}\sum_s(e_{hsg}-e_{\mathrm Qsg})$; they describe coverage across cases, not independent training repetitions or per-case significance.

\begin{figure}[!htbp]
 \centering
 \includegraphics[width=\textwidth]{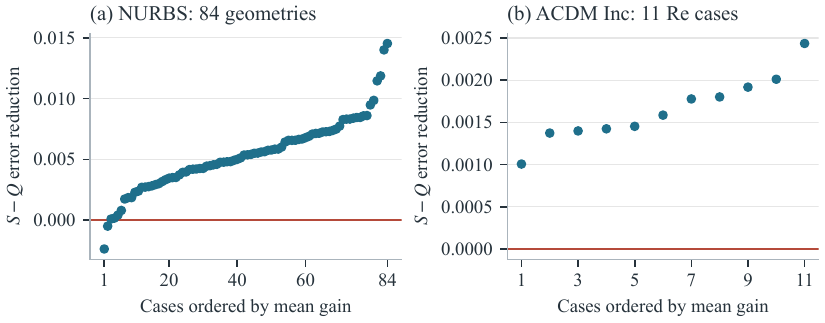}
 \caption{\textbf{Complete case-level coverage of the shared-summary comparison.} Each point is one geometry or Reynolds case, averaged across three training seeds and ordered by its $S-Q$ gain. Positive values favor Q; 82/84 NURBS geometries and 11/11 cylinder cases improve. Points are descriptive case means, not separate significance tests.}
 \label{fig:readout-case-gains}
\end{figure}

\paragraph{Results.}
On NURBS, S and Q have mean errors $0.08479\pm0.00829$ and $0.07940\pm0.00621$; on ACDM \textit{Inc}, they give $0.02210\pm0.00220$ and $0.02045\pm0.00226$ (sample SD over three seeds).
Q improves on S in all three seeds of each setting, reducing case-equal mean error by 6.36\% on NURBS and 7.48\% on ACDM \textit{Inc}.
The adjusted $\mathrm S-\mathrm Q$ intervals are $[0.00297,0.00803]$ and $[0.00105,0.00228]$, respectively.
Tables~\ref{tab:readout-per-seed}--\ref{tab:readout-distribution} give all seed results and paired contrasts; Figure~\ref{fig:readout-case-gains} includes every case, including the two NURBS cases with negative mean gains.
These results favor query-conditioned aggregation over the tested shared-summary readout while preserving both alternatives' coordinate-dependent output capability.

\paragraph{Post-hoc sensitivity to training-seed uncertainty.}
As a sensitivity analysis, we hold the evaluated cases fixed and form one paired mean gain $d_s=G^{-1}\sum_g(e_{\mathrm Ssg}-e_{\mathrm Qsg})$ per training seed.
The three NURBS gains are $0.003203$, $0.007701$, and $0.005278$; the ACDM \textit{Inc} gains are $0.001992$, $0.001458$, and $0.001510$.
Assuming normally distributed seed-level gains, a two-sided 97.5\% Student-$t$ interval is $\bar d\pm t_{0.9875,2}s_d/\sqrt{3}$, where $s_d$ is their sample standard deviation.
It gives $[-0.00267,0.01346]$ on NURBS and $[0.00060,0.00271]$ on ACDM \textit{Inc}.
This assesses retraining uncertainty for the observed cases, whereas the prespecified crossed bootstrap also resamples cases; the normality assumption is difficult to assess with only three seeds.
All observed seed gains remain positive in both settings, while the NURBS inference about mean gain across retraining is sensitive to the interval construction.
The prespecified crossed-bootstrap comparisons remain the primary analysis.
\begin{table}[!htbp]
\centering
\small
\caption{\textbf{Readout errors for every training seed.} Frames are averaged within each case, then cases are weighted equally. Positive $S-Q$ favors query-conditioned aggregation.}
\label{tab:readout-per-seed}
\setlength{\tabcolsep}{5pt}
\begin{tabular}{@{}lrrrrrr@{}}
\toprule
Setting & Seed & B0 & N & S & Q & $S-Q$ \\
\midrule
NURBS & 1 & $0.11708$ & $0.10617$ & $0.07883$ & $0.07563$ & $0.00320$ \\
NURBS & 2 & $0.10497$ & $0.09328$ & $0.09426$ & $0.08656$ & $0.00770$ \\
NURBS & 3 & $0.11222$ & $0.10324$ & $0.08128$ & $0.07600$ & $0.00528$ \\
\midrule
ACDM \textit{Inc} & 1 & $0.03315$ & $0.02209$ & $0.02196$ & $0.01997$ & $0.00199$ \\
ACDM \textit{Inc} & 2 & $0.03073$ & $0.02441$ & $0.02437$ & $0.02291$ & $0.00146$ \\
ACDM \textit{Inc} & 3 & $0.02484$ & $0.01937$ & $0.01998$ & $0.01847$ & $0.00151$ \\
\bottomrule
\end{tabular}
\end{table}
\begin{table}[!htbp]
\centering
\small
\caption{\textbf{Paired readout contrasts and case coverage.} All intervals here are pointwise 95\%; adjusted intervals for the two primary $S-Q$ tests appear in Table~\ref{tab:readout-attribution}. Case medians and positive counts use each case\textquotesingle s three-seed mean, not per-case significance tests. All six contrasts improve in 3/3 training seeds.}
\label{tab:readout-distribution}
\setlength{\tabcolsep}{5pt}
\begin{tabular}{@{}llrrrr@{}}
\toprule
Setting & Contrast & Mean & 95\% interval & Case median & Cases $>0$ \\
\midrule
NURBS & $S-Q$ & $0.00539$ & $[0.00325, 0.00767]$ & $0.00537$ & 82/84 \\
NURBS & $N-Q$ & $0.02150$ & $[0.00706, 0.03170]$ & $0.01967$ & 84/84 \\
NURBS & $B0-Q$ & $0.03203$ & $[0.01898, 0.04270]$ & $0.02920$ & 84/84 \\
\midrule
ACDM \textit{Inc} & $S-Q$ & $0.00165$ & $[0.00111, 0.00216]$ & $0.00159$ & 11/11 \\
ACDM \textit{Inc} & $N-Q$ & $0.00151$ & $[0.00048, 0.00269]$ & $0.00078$ & 9/11 \\
ACDM \textit{Inc} & $B0-Q$ & $0.00912$ & $[0.00613, 0.01299]$ & $0.00960$ & 11/11 \\
\bottomrule
\end{tabular}
\end{table}

\paragraph{Correction of the same state prediction across four settings.}
A separate evaluation of the ten-seed dual-path checkpoints compares each output with its own uncorrected Gaussian prediction, keeping the state, inputs, and weights fixed.
Table~\ref{tab:readout-same-checkpoint} uses complete test intervals, equal-case weighting, and the same crossed bootstrap, with ten resampled seeds and unadjusted 95\% intervals.
RNG seeds are 2026091950--2026091953 in ACDM/NURBS/Harmonics/Skeleton order.
Every training seed improves in each setting.
This measures correction of an existing prediction; the separately trained factorial cells measure the value of retaining either interface under the staged training scheme.
\begin{table}[!htbp]
\centering
\small
\caption{\textbf{Correction at a fixed checkpoint.} Within each of the ten-seed full models, the Gaussian state and its uncorrected prediction are held fixed; the gain is error before minus after correction. These are separate readout evaluations of the factorial full models, not retrained state-only comparisons.}
\label{tab:readout-same-checkpoint}
\setlength{\tabcolsep}{5pt}
\begin{tabular}{@{}lrrrr@{}}
\toprule
Setting & Mean gain & Pointwise 95\% interval & Seeds $>0$ & Cases $>0$ \\
\midrule
ACDM \textit{Inc} & $0.00880$ & $[0.00714, 0.01028]$ & 10/10 & 11/11 \\
NURBS & $0.04023$ & $[0.03318, 0.04685]$ & 10/10 & 84/84 \\
Harmonics & $0.04384$ & $[0.03984, 0.04799]$ & 10/10 & 83/83 \\
Skeleton & $0.05046$ & $[0.04488, 0.05666]$ & 10/10 & 53/53 \\
\bottomrule
\end{tabular}
\end{table}

\FloatBarrier
\subsection{Physical and robustness diagnostics}
Physical diagnostics use all 6,039 eligible cylinder test fields per seed; robustness tests use a 220-field subset, with 20 fields per test trajectory.
For the fixed cylinder, the near-body region contains valid cells within two equivalent cylinder radii of the body center; the wake region starts two radii downstream and extends three radii on either side of the centerline.
Velocity derivatives use centered differences with the physical $dx,dy$ recorded by PhiFlow and are evaluated only where the center and four stencil neighbors are fluid.
Boundary-normal error uses first-fluid-layer cells with a four-neighbor solid contact and the radial outward normal of the circular cylinder.
All regional and differential diagnostics compare predictions with ground truth after reversing channel normalization.
Near-body and wake errors concatenate the physical-unit UVP values within the respective region before taking the relative norm.
Writing $\mathbf u=(u,v)$, the two reported RMSE diagnostics are
\begin{align}
 E_{\mathrm{div}}&=\sqrt{\left\langle(\nabla\!\cdot\hat{\mathbf u}-\nabla\!\cdot\mathbf u)^2\right\rangle_{\mathrm{interior}}}, &
 E_{\mathrm{normal}}&=\sqrt{\left\langle\big((\hat{\mathbf u}-\mathbf u)\cdot n\big)^2\right\rangle_{\mathrm{boundary}}}.
\end{align}
The brackets denote the mean over the indicated cells, not a residual against zero.
Vorticity error is $\lVert\hat\omega-\omega\rVert_2/\max(\lVert\omega\rVert_2,10^{-12})$, with $\omega=\partial_xv-\partial_yu$ on the same interior stencil.
These diagnostics are computed per frame and then averaged over test frames and training seeds.

For missing-sensor tests, one seeded sensor-index subset is removed from every M4 lag without zero imputation.
Noise is independent Gaussian perturbation $\eta\sim\mathcal N(0,\alpha^2)$ added to each normalized sensor value, with $\alpha\in\{0.02,0.05\}$; coordinates are unchanged.
Each training seed uses a fixed validation-selected checkpoint across sensor conditions; corruption results average seeds 20260827/20260828/20260829, with identical perturbations across methods for each case and frame.
Table~\ref{tab:128inc-robustness} reports the mean and sample standard deviation across training seeds 123/456/789 after that corruption average; the clean condition is evaluated once per training seed.
\begin{table}[!htbp]
\centering
\small
\caption{Practical comparison with the recurrent-assimilation control. Errors use the $128_{\mathrm{inc}}$ evaluator unless noted. Detailed model-level results follow below.}
\label{tab:practical-summary}
\setlength{\tabcolsep}{3.5pt}
\begin{tabular}{>{\raggedright\arraybackslash}p{4.05cm}>{\raggedright\arraybackslash}p{3.35cm}>{\raggedright\arraybackslash}p{4.25cm}}
\toprule
Evidence and protocol & \textsc{GaussAssim} & Recurrent assimilation \\
\midrule
Raw RMSE $(u/v/p)$, complete interval & $(5.8,4.6,0.0781){\times}10^{-3}$ & $(5.3,4.5,0.0788){\times}10^{-3}$ \\
Additive noise, $0.02\sigma/0.05\sigma$ & $0.0340/0.0666$ & $0.0336/0.0661$ \\
Missing sensors, $25\%/50\%$ & $0.2132/0.5134$ & $0.2339/0.4233$ \\
Full-field latency, RTX 5060 Ti & $18.72$ ms, $40$ MiB & $16.32$ ms, $45$ MiB \\
\bottomrule
\end{tabular}
\end{table}
\begin{table}[!htbp]
\centering
\small
\caption{Physical-unit diagnostics on the complete ACDM \textit{Inc} interval, averaged over three training seeds. Near-body and wake norms use denormalized UVP. Divergence and boundary-normal RMSE compare prediction with GT, not with zero; derivatives use physical grid spacing and valid fluid stencils.}
\label{tab:128inc-physical}
\setlength{\tabcolsep}{5pt}
\begin{tabular*}{\linewidth}{@{\extracolsep{\fill}}lrrrrr@{}}
\toprule
\multicolumn{6}{l}{\textbf{(a) Field and regional errors}} \\
\midrule
Gaussian model & RMSE-$u$ & RMSE-$v$ & RMSE-$p$ & Near-body rel. & Wake rel. \\
\midrule
Current-frame encoding & 0.0058 & 0.0051 & 8.37e-05 & \textbf{0.0082} & 0.0128 \\
Joint-window encoding & 0.0085 & 0.0070 & 1.10e-04 & 0.0102 & 0.0161 \\
Recurrent assimilation & \textbf{0.0053} & \textbf{0.0045} & 7.88e-05 & 0.0101 & 0.0133 \\
\midrule
\textsc{GaussAssim} & 0.0058 & 0.0046 & \textbf{7.81e-05} & 0.0095 & \textbf{0.0119} \\
\bottomrule
\end{tabular*}
\par\medskip
\begin{tabular*}{\linewidth}{@{\extracolsep{\fill}}lrrr@{}}
\toprule
\multicolumn{4}{l}{\textbf{(b) Differential and boundary errors}} \\
\midrule
Gaussian model & Div. RMSE & Vort. rel. & Boundary $u_n$ RMSE \\
\midrule
Current-frame encoding & \textbf{0.0283} & \textbf{0.0360} & \textbf{0.0029} \\
Joint-window encoding & 0.0372 & 0.0449 & 0.0040 \\
Recurrent assimilation & 0.0397 & 0.0429 & 0.0044 \\
\midrule
\textsc{GaussAssim} & 0.0465 & 0.0476 & 0.0046 \\
\bottomrule
\end{tabular*}
\end{table}
\paragraph{Physical diagnostics before and after query correction.}
\label{app:paired-physics}
To distinguish the effect of $\Delta q$ from differences between trained models, we compare $\hat q^b$ and $\hat q^b+\Delta q$ from the same checkpoint on identical fields. ACDM uses the three full-model checkpoints and all 6,039 fields per seed, with the raw-unit diagnostics defined above. FlowBench uses three full-model checkpoints per family and targets 228, 230, \ldots, 240.

On FlowBench, $x$ indexes grid columns and $y$ grid rows, with $dx=dy=1/32$ in simulation units. Centered derivatives are scored where the full $3\times3$ stencil lies in fluid cells with fluid fraction at least $0.999$. Near-body normal-velocity RMSE uses pure-fluid cells in the first eight-neighbor layer adjacent to the solid, with normals $n=\nabla\mathrm{SDF}/\|\nabla\mathrm{SDF}\|_2$; outer-grid cells and points with gradient norm at most $10^{-10}$ are excluded. Divergence and vorticity use the ground-truth error formulas above after inverse channel normalization; field reconstruction uses Eq.~\ref{eq:nrell2}. Within each seed, ACDM weights test fields equally; FlowBench averages frames within trajectories, trajectories within geometries, and geometries equally. Reported changes compare the resulting three-seed means.

\begin{table}[!htbp]
\centering\small
\caption{\textbf{Same-checkpoint physical diagnostics on ACDM.} Three-seed means; adding $\Delta q$ improves all three metrics in every seed.}
\label{tab:paired-physics-acdm}
\begin{tabular}{lcc}\toprule
Metric & Base without $\Delta q$ & Base $+\Delta q$\\\midrule
Divergence RMSE & .04991 & \textbf{.04647}\\
Vorticity relative error & .05676 & \textbf{.04758}\\
Boundary-normal velocity RMSE & .005907 & \textbf{.004635}\\\bottomrule
\end{tabular}
\end{table}

On ACDM, the current-frame baseline's divergence error of $0.0283$ belongs to a separately trained one-snapshot encoder, not the uncorrected Base of \method{}. The latter first propagates and assimilates a four-frame window. Its divergence error is already higher before correction; $\Delta q$ reduces this error, as well as vorticity and boundary-normal errors (Table~\ref{tab:paired-physics-acdm}).

\begin{table}[!htbp]
\centering\small
\caption{\textbf{Same-checkpoint changes on FlowBench.} Percentage change in three-seed mean error relative to Base; negative values indicate improvement.}
\label{tab:paired-physics-flowbench}
\begin{tabular}{lrrrr}\toprule
Family & Field & Vorticity & Normal velocity & Divergence\\\midrule
NURBS & $-35.0\%$ & $-16.1\%$ & $-2.4\%$ & $+2.9\%$\\
Harmonics & $-32.0\%$ & $-14.4\%$ & $-6.0\%$ & $+10.2\%$\\
Skeleton & $-34.2\%$ & $-13.0\%$ & $-2.5\%$ & $+4.3\%$\\\bottomrule
\end{tabular}
\end{table}

On FlowBench, correction reduces field, vorticity, and near-body normal-velocity errors, with smaller relative increases in divergence error (Table~\ref{tab:paired-physics-flowbench}). These diagnostics identify a specific trade-off rather than uniform physical degradation. The reconstruction loss does not explicitly constrain these differential quantities. Spatially coupled correction and physics-aware regularization of the final field are natural extensions.
\begin{table}[!htbp]
\centering
\small
\caption{Zero-shot robustness on the 220-field $128_{\mathrm{inc}}$ subset. Gaussian noise uses normalized units; sensor removal is shared across M4 lags. Each training seed first averages three corruption seeds, then values report mean $\pm$ sample standard deviation across three training seeds (clean uses one evaluation per seed).}
\label{tab:128inc-robustness}
\setlength{\tabcolsep}{2.0pt}
\begin{tabular*}{\linewidth}{@{\extracolsep{\fill}}lrrrr@{}}
\toprule
Sensor condition & \shortstack{Current-frame\\encoding} & \shortstack{Joint-window\\encoding} & \shortstack{Recurrent\\assimilation} & \textsc{GaussAssim} \\
\midrule
Clean & 0.0210 $\pm$ 0.0041 & 0.0268 $\pm$ 0.0052 & 0.0220 $\pm$ 0.0015 & 0.0202 $\pm$ 0.0026 \\
Noise $0.02\sigma$ & 0.0397 $\pm$ 0.0076 & 0.0422 $\pm$ 0.0117 & 0.0336 $\pm$ 0.0041 & 0.0340 $\pm$ 0.0060 \\
Noise $0.05\sigma$ & 0.0809 $\pm$ 0.0146 & 0.0804 $\pm$ 0.0235 & 0.0661 $\pm$ 0.0124 & 0.0666 $\pm$ 0.0127 \\
25\% missing & 0.2885 $\pm$ 0.1544 & 0.2213 $\pm$ 0.0460 & 0.2339 $\pm$ 0.1416 & 0.2132 $\pm$ 0.0444 \\
50\% missing & 1.3761 $\pm$ 1.6238 & 0.5143 $\pm$ 0.1112 & 0.4233 $\pm$ 0.0563 & 0.5134 $\pm$ 0.1505 \\
\bottomrule
\end{tabular*}
\end{table}
\begin{table}[!htbp]
\centering
\small
\caption{Efficiency on one NVIDIA GeForce RTX 5060 Ti. Inference latency and peak memory use batch size 1 and full-field decoding, excluding data loading. Steps and sampled queries cover 45 epochs: continuous state training for recurrent assimilation, or 30 Base epochs followed by 15 frozen-Base correction epochs for \textsc{GaussAssim}. Train h is estimated from the modification-time difference between the run configuration and final checkpoint; PySHRED uses direct timing from its training log. $^{\dagger}$Architecture-inspired local controls (Appendix~\ref{app:baselines}).}
\label{tab:128inc-efficiency}
\setlength{\tabcolsep}{2.8pt}
\begin{tabular*}{\linewidth}{@{\extracolsep{\fill}}lrrrrrr@{}}
\toprule
Method & Params. & \shortstack{Latency\\(ms)} & \shortstack{Peak\\MiB} & Steps & \shortstack{Query\\samples} & \shortstack{Train\\h} \\
\midrule
\multicolumn{7}{@{}l}{\textit{Compared baselines}} \\
PySHRED~\citep{ye2025pyshred} & 0.46M & 0.92 & 57 & 108.1k & -- & 0.17 \\
Senseiver~\citep{santos2023senseiver} & 1.34M & 15.05 & 113 & 108.1k & 7.08B & 2.72 \\
S-NOT$^{\dagger}$~\citep{liu2026snot} & 0.32M & 2.25 & 31 & 108.1k & 7.08B & 1.23 \\
FieldFormer$^{\dagger}$~\citep{bhardwaj2025fieldformer} & 0.35M & 3.58 & 36 & 108.1k & 7.08B & 1.69 \\
\midrule
\multicolumn{7}{@{}l}{\textit{Gaussian controls (this work)}} \\
Current-frame encoding & 0.92M & 3.66 & 42 & 108.1k & 7.08B & 1.69 \\
Joint-window encoding & 1.03M & 3.89 & 44 & 108.1k & 7.08B & 1.39 \\
Recurrent assimilation & 1.06M & 16.32 & 45 & 108.1k & 7.08B & 2.63 \\
\midrule
\textsc{GaussAssim} & 1.28M & 18.72 & 40 & 108.1k & 7.08B & 2.84 \\
\bottomrule
\end{tabular*}
\end{table}
\FloatBarrier

On the complete held-out interval, \method{} has the lowest joint normalized error and wake-region error, while recurrent assimilation gives the lowest raw $u/v$ RMSE and current-frame encoding gives the lowest divergence, vorticity, and boundary-normal errors.
The complete model gives the lowest pressure RMSE.
These rankings distinguish field-value accuracy from agreement with reference derivatives and near-boundary velocity; none of these models is trained with divergence, vorticity, or boundary residuals.
Under normalized additive noise, \method{} changes from $0.0202$ to $0.0340$ at $0.02\sigma$ and $0.0666$ at $0.05\sigma$.
Table~\ref{tab:128inc-robustness} characterizes zero-shot robustness under progressive sensor removal.
Full-field decoding takes $18.7$ ms at batch size one on the reported RTX 5060 Ti, compared with $16.3$ ms for the state-only Gaussian model.

\subsection{Runtime role diagnostic}
\label{app:runtime-roles}
We evaluate inference-time path switches on the trained dual-path checkpoints for seeds 123/456/789, without retraining.
Each seed uses five evenly spaced eligible test windows per held-out Reynolds trajectory on \datasetinc{} and the first eligible test window per NURBS geometry: $3\times11\times5=165$ and $3\times84=252$ window evaluations, respectively.
Predictions are paired at the same fluid queries within each window.
With query correction disabled, repeated assimilation is compared with initialization-only inference after each sampled observation:
\begin{equation}
 B_{\mathrm{state}}^{(m)}=\frac{1}{|\mathcal R|}\sum_{r\in\mathcal R}
 \left(e^{(m)}_{r,\mathrm{init}}-e^{(m)}_{r,\mathrm{repeat}}\right).
 \label{eq:runtime-state-benefit}
\end{equation}
Here $m$ indexes M4 observations, $\mathcal R$ contains the Re cases or geometries, and $e^{(m)}_{r,j}$ averages joint normalized relative error over sampled windows and seeds for case $r$ under switch $j$.

The error increase from disabling repeated assimilation grows across M4, reaching $0.542$ on \datasetinc{} and $0.743$ on NURBS.

For spatial comparisons at the target time, define $d_j(x)=\|\tilde{\hat q}_j(x)-\tilde q(x)\|_2$ using training-normalized channels, with $j\in\{\mathrm{init},\mathrm{repeat},\mathrm{full}\}$.
The first two settings disable query correction; the full setting enables both paths.
Pointwise state and query benefits are $d_{\mathrm{init}}-d_{\mathrm{repeat}}$ and $d_{\mathrm{repeat}}-d_{\mathrm{full}}$, respectively.
Correction magnitude is $\|\tilde{\hat q}_{\mathrm{full}}-\tilde{\hat q}_{\mathrm{repeat}}\|_2$, and Base error is $d_{\mathrm{repeat}}$.

Pearson correlations and top-20\% benefit-set Jaccard overlaps are computed within each window and averaged over windows and seeds.

These switches characterize the trained model's behavior; Table~\ref{tab:dual-path} evaluates separately trained configurations.
Within each window, the Base high-error quartile receives $0.0282$ more mean query benefit than the remaining points on \datasetinc{} and $0.0940$ more on NURBS, after averaging over windows and seeds.
Pointwise 95\% intervals exclude zero in both settings; they use 100,000 bootstrap resamples of Re/geometry means after averaging the selected windows and three seeds within each case.

\begin{figure}[H]
  \centering
  \includegraphics[width=\textwidth]{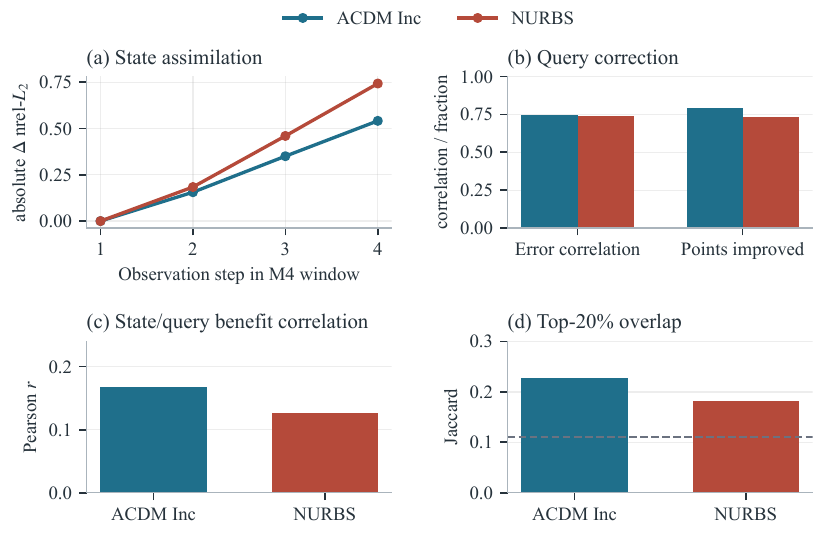}
  \caption{\textbf{Roles of the two observation paths.} (a) Disabling repeated assimilation increases error more at later M4 steps. (b) Larger corrections coincide with higher Base error, and query correction improves most evaluated points. (c) Pointwise state/query benefits are weakly correlated. (d) Their top-20\% benefit subsets overlap partially; the dashed line marks the $0.111$ independent-set Jaccard reference.}
  \label{fig:path-roles}
\end{figure}

\FloatBarrier
\section{Extended Evaluation Settings}
\label{app:extensions}
\subsection{Pressure-only cylinder reconstruction}
A pressure-only variant reconstructs the $128\times64$ field from eight surface-adjacent probes over four consecutive, target-inclusive snapshots.
It retains the cylinder's 70/10/11 Reynolds-stratified split and 200-frame startup removal (Appendix~\ref{app:protocols}). Targets use stride two; pressure normalization uses every twentieth training frame.
Normalized pressure relative errors over fluid cells are averaged across 20 evenly spaced eligible fields per test trajectory (220 per seed), then summarized as mean $\pm$ sample SD across seeds 123/456/789.
The 30-epoch Gaussian Base obtains $0.02070\pm0.00212$; 15 query-training epochs on the frozen Base yield $0.01433\pm0.00346$.

\subsection{Restricted-ALE propagation}
Restricted-ALE replaces the default center transition with self-advection while retaining state assimilation and query correction.
Let $\bar Z_{\tau-1}$ be the previous state after primitive self-attention and layer normalization, with centers and amplitudes unchanged.
At each center, its primitive field gives normalized UVP, whose first two channels are inverted using the training means and standard deviations to obtain $\hat{\mathbf u}_k=(\hat u_k,\hat v_k)$ in the dataset's velocity units.
Define the norm clip $\mathcal C_a(v)=v\min\{1,a/(\|v\|_2+10^{-8})\}$ and set $(\bar u_k,\bar v_k)=\mathcal C_{v_{\max}}(\hat{\mathbf u}_k)$.
On FlowBench, centers use normalized grid-axis order for a grid of shape $(n_0,n_1)$, so the velocity components are swapped and divided by the corresponding grid intervals:
\begin{align}
 \mathbf v_k^{\mathrm{coord}}&=\left(\frac{\bar v_k}{n_0-1},\frac{\bar u_k}{n_1-1}\right),\\
 \rho_k&=\operatorname{sigmoid}M_\theta(\bar Z_{\tau-1,k},g(\mu_k),\zeta,\mathbf v_k^{\mathrm{coord}}),\\
 \widetilde\mu_{\tau k}&=\mu_{\tau-1,k}+f_k^2(3-2f_k)(p_k-\mu_{\tau-1,k}).
 \label{eq:ale}
\end{align}
Here $p_k=\operatorname{clamp}_{[0,1]^2}\!\left(\mu_{\tau-1,k}+\mathcal C_{\delta_{\max}}(\eta\rho_k\mathbf v_k^{\mathrm{coord}})\right)$ and $f_k=\operatorname{clamp}_{[0,1]}F(p_k)$, where $F$ is the bilinearly sampled fluid-fraction channel.
The FlowBench runs use $(n_0,n_1)=(128,512)$, $\eta=1$, $v_{\max}=2$ in dataset velocity units, and $\delta_{\max}=0.01$ in normalized coordinates.
The configured step multiplier $\eta$ operates on grid-scaled velocity; it is not identified with the physical sampling interval.
The factor $f_k^2(3-2f_k)$ smoothly attenuates displacement near solids rather than projecting the center onto the fluid domain.
The cylinder variant instead uses normalized physical $(x,y)$ coordinates and $\mathbf v_k^{\mathrm{coord}}=(\bar u_k/L_x,\bar v_k/L_y)$ with domain lengths $(L_x,L_y)=(4,2)$, configured step multiplier $\eta=0.05$, and $\delta_{\max}=0.025$.
Its velocity clip is also $v_{\max}=2$; the same attenuation samples the cylinder's fluid mask.
Other primitive attributes retain the default learned transition with its center increment disabled.
The self-advection step precedes current-snapshot assimilation and uses the previous primitive field, not the query-corrected output.
Dense UVP fields supervise reconstruction; there is no separate ground-truth velocity loss on center motion.
This learned restricted-ALE prior couples center motion to the model's own reconstructed velocity.

\begin{table}[!htbp]
\centering
\small
\caption{Default and restricted-ALE transitions, with and without query correction. Entries are frame-equal normalized relative error, mean $\pm$ sample standard deviation over three seeds. The cylinder uses the 220-field subset; periodic families use complete test intervals.}
\label{tab:mechanism}
\setlength{\tabcolsep}{4pt}
\begin{tabular}{@{}lrrrr@{}}
\toprule
Setting & \shortstack{Recurrent\\assimilation} & \textsc{GaussAssim} & \shortstack{Restricted-ALE\\state} & \shortstack{Restricted-ALE\\+ query} \\
\midrule
ACDM \textit{Inc} & 0.0220 $\pm$ 0.0015 & 0.0202 $\pm$ 0.0026 & 0.0232 $\pm$ 0.0029 & 0.0215 $\pm$ 0.0027 \\
NURBS & 0.1043 $\pm$ 0.0041 & 0.0777 $\pm$ 0.0010 & 0.1223 $\pm$ 0.0097 & 0.0789 $\pm$ 0.0057 \\
Harmonics & 0.1202 $\pm$ 0.0027 & 0.0929 $\pm$ 0.0050 & 0.1299 $\pm$ 0.0075 & 0.0898 $\pm$ 0.0020 \\
Skeleton & 0.1201 $\pm$ 0.0009 & 0.0961 $\pm$ 0.0112 & 0.1501 $\pm$ 0.0083 & 0.0948 $\pm$ 0.0024 \\
\midrule
Periodic avg. & 0.1149 & 0.0889 & 0.1341 & 0.0878 \\
\bottomrule
\end{tabular}
\end{table}
\begin{table}[!htbp]
\centering
\small
\caption{Geometry-level paired effect of restricted-ALE self-advection in the dual-path model. Positive differences favor restricted-ALE.}
\label{tab:ale-paired}
\begin{tabular}{lrrr}
\toprule
Family & Default$-$ALE & 95\% interval & Wins \\
\midrule
NURBS & -0.0004 & [-0.0036, 0.0015] & 49/84 \\
Harmonics & 0.0032 & [0.0020, 0.0044] & 66/83 \\
Skeleton & 0.0023 & [-0.0015, 0.0087] & 26/53 \\
\bottomrule
\end{tabular}
\end{table}
With query correction, restricted-ALE attains a periodic three-family mean of $0.0878$, compared with $0.0889$ for the default transition.
Its frame-equal mean improves on Harmonics and Skeleton but increases on NURBS and the cylinder; only the Harmonics paired interval excludes zero (Table~\ref{tab:ale-paired}).
Observation correction improves both transitions, while the relative benefit of self-advection varies with the task.

\clearpage
\section{Geometry-OOD Reconstruction}
\label{app:geomood}
\begin{table}[!htbp]
\centering
\small
\caption{Geometry-OOD reconstruction: normalized UVP relative error, mean $\pm$ sample standard deviation over three seeds. Each test geometry contributes ten frames; Average weights the three families equally. Best means in this comparison are bolded. $^{\dagger}$Architecture-inspired local controls (Appendix~\ref{app:baselines}).}
\label{tab:geomood}
\setlength{\tabcolsep}{5pt}
\begin{tabular*}{\linewidth}{@{\extracolsep{\fill}}lrrrr@{}}
\toprule
Method & NURBS & Harmonics & Skeleton & Average \\
\midrule
\multicolumn{5}{@{}l}{\textit{Compared baselines}} \\
S-NOT$^{\dagger}$~\citep{liu2026snot} & 0.4816 $\pm$ 0.0317 & 0.6113 $\pm$ 0.0253 & 0.5960 $\pm$ 0.0167 & 0.5630 \\
FieldFormer$^{\dagger}$~\citep{bhardwaj2025fieldformer} & 0.4619 $\pm$ 0.0104 & 0.5927 $\pm$ 0.0341 & 0.5207 $\pm$ 0.0932 & 0.5251 \\
Senseiver~\citep{santos2023senseiver} & 0.4674 $\pm$ 0.0167 & 0.5908 $\pm$ 0.0055 & 0.4838 $\pm$ 0.1067 & 0.5140 \\
\midrule
\multicolumn{5}{@{}l}{\textit{Gaussian variants (this work)}} \\
Current-frame encoding & 0.4677 $\pm$ 0.0427 & 0.6441 $\pm$ 0.0306 & 0.5561 $\pm$ 0.0341 & 0.5560 \\
Joint-window encoding & 0.4620 $\pm$ 0.0387 & 0.5867 $\pm$ 0.0745 & 0.5047 $\pm$ 0.0766 & 0.5178 \\
Recurrent assimilation & 0.4541 $\pm$ 0.0608 & 0.5453 $\pm$ 0.0095 & \textbf{0.4699 $\pm$ 0.0414} & 0.4898 \\
Restricted-ALE state & 0.4244 $\pm$ 0.0202 & 0.5979 $\pm$ 0.0426 & 0.5105 $\pm$ 0.0738 & 0.5109 \\
Restricted-ALE + query & \textbf{0.4239 $\pm$ 0.0314} & 0.5952 $\pm$ 0.0326 & 0.5081 $\pm$ 0.0716 & 0.5090 \\
\midrule
\textsc{GaussAssim} & 0.4280 $\pm$ 0.0451 & \textbf{0.5450 $\pm$ 0.0103} & 0.4728 $\pm$ 0.0379 & \textbf{0.4819} \\
\bottomrule
\end{tabular*}
\end{table}

\paragraph{Task and partitions.}
This stress test reconstructs fields on held-out geometries using fixed family-specific geometry partitions established after exploratory experiments.
Each geometry contributes one Reynolds-number trajectory; the available inputs are S16/M4 near-body observations, geometry features, and normalized $\log Re$ (current-frame encoding uses only the current snapshot).
NURBS has 50 initial training, 16 validation, and 17 test geometries; final fitting combines the first two groups into 66 training geometries.
Harmonics uses 62 development and 15 test geometries; three development-only folds select training duration before refitting on all 62.
Their training/validation/development-check sizes are 40/11/11, 42/10/10, and 42/10/10 geometries, respectively; none includes the 15 final test geometries.
Skeleton uses 45 training geometries and five test geometries: the first 85\% of eligible frames on the 45 geometries train the models, and the remaining 15\% form the validation set on those same geometries.
All methods use seeds 123, 456, and 789 and the same final test membership within each family.

\paragraph{Training and selection.}
For NURBS, each method's refit duration is the median validation-best epoch from its three initial runs; Harmonics uses the median validation-best epoch across its three development folds.
In the order current-frame encoding, joint-window encoding, Senseiver, FieldFormer, S-NOT, and recurrent assimilation, the NURBS durations are 15/15/11/8/15/8 epochs and the Harmonics durations are 8/8/10/19/5/19 epochs.
NURBS and Harmonics evaluate the final fixed-epoch checkpoint; their retained monitoring subsets are part of refit training and do not select checkpoints.
Skeleton trains for up to 30 epochs, with patience five, and selects the checkpoint with the lowest geometry-averaged validation relative error.
The query branch then trains for 15 additional epochs on the frozen, selected Gaussian Base and uses its final checkpoint; restricted-ALE variants retain the corresponding family schedule and use a final 15-epoch query stage when present.
The Harmonics Gaussian configuration additionally modulates sensor embeddings with the global geometry/condition code before sensor self-attention; this option is not used in the primary experiments.

\paragraph{Scoring and outcome.}
Targets lie in stored frames $[60,240)$, with candidate stride two and observation-history stride four.
Ten evenly spaced eligible target frames per test geometry are evaluated on the full fluid grid, giving 170/150/50 fields per seed for NURBS/Harmonics/Skeleton.
For each frame, joint normalized UVP relative error is $\|\hat q-q\|_2/\max(\|q\|_2,10^{-8})$ over all fluid points and channels; fields use training-derived channel normalization.
Frame errors are averaged within each seed, then reported as mean $\pm$ sample standard deviation across the three seeds; equal frame counts also give equal geometry weighting.
The final column averages the three family means equally.
The dual-path model leads this average, while family-specific leaders differ on NURBS and Skeleton.
\clearpage
\section{Additional Reconstruction and Design Evaluations}
\label{app:additional-evaluations}
The following experiments examine the information used by the decoder, robustness to sensing and evaluation conditions, additional reconstruction baselines, and sustained recurrence. Unless stated otherwise, errors use the training-normalized joint UVP relative $L^2$ metric in Eq.~\ref{eq:nrell2}. Means and sample standard deviations summarize independent training seeds, not individual fields.

\subsection{Direct use of Gaussian coefficients and learned features}
\label{app:decoder-ablation}
The Gaussian coefficients $a_t\in\mathbb R^{K\times3}$ provide a spatially weighted UVP estimate, whereas $h_t\in\mathbb R^{K\times96}$ supplies learned features to the recurrent update and Base decoder. To test their direct readout roles, we freeze each of three ACDM recurrent models and fine-tune decoder copies for 15 epochs. Query correction is disabled, coordinates remain available, and the recurrent state retains both $a_t$ and $h_t$ in every variant. Only the decoder's direct access to one component is removed. Evaluation covers all 6,039 fields from the 11 Reynolds-held-out test trajectories. Table~\ref{tab:decoder-ablation} shows that using both components improves every seed; $h_t$ improves accuracy rather than being necessary for spatially varying outputs.
\begin{table}[!htbp]
\centering\small
\caption{\textbf{Gaussian decoder inputs.} Three-seed mean $\pm$ sample SD with fixed recurrent models and fine-tuned readouts.}
\label{tab:decoder-ablation}
\begin{tabular}{lc}\toprule
Direct decoder inputs & Reconstruction error\\\midrule
Both $a_t$ and $h_t$ & $\mathbf{0.02074\pm0.00205}$\\
Without $a_t$ & $0.02611\pm0.00201$\\
Without $h_t$ & $0.03956\pm0.00064$\\\bottomrule
\end{tabular}
\end{table}

\subsection{Evaluation outside the periodicity-screening interval}
\label{app:outside-screen}
The periodic FlowBench benchmark screens each geometry--Reynolds trajectory on the common interval $[60,240)$ before applying temporal train/validation/test partitions. Preliminary flow-evolution diagnostics motivated excluding the first 60 frames to reduce initial-development effects and using a 180-frame window near the end of the 242-frame recordings. Selection still requires ground-truth temporal correlation at least $0.8$ and cycle discrepancy at most $0.4$; a frame index alone does not establish periodicity. The retained cohort contains 227 NURBS, 243 Harmonics, and 133 Skeleton trajectories.

We evaluate the existing three-seed models on the same retained trajectories at targets 12, 36, and 58 before the screen, and 240 after it. Each prediction uses four observations at stride four and the original 16-sensor layout. Errors are averaged within each geometry, then equally across geometries. Table~\ref{tab:outside-screen} reveals larger errors at the earliest sampled time, with substantially lower errors at the remaining times. The recordings end at frame 241, so evaluation substantially beyond the screening interval requires longer recordings.
\begin{table}[!htbp]
\centering\small
\caption{\textbf{Frozen-model evaluation around the screening interval.} Three-seed means $\pm$ sample SD, with geometry-equal aggregation.}
\label{tab:outside-screen}
\setlength{\tabcolsep}{4pt}
\begin{tabular}{lcccc}\toprule
Family & Before: 12 & Before: 36 & Before: 58 & After: 240\\\midrule
NURBS & $.49474\pm.00816$ & $.07620\pm.00130$ & $.06908\pm.00166$ & $.07623\pm.00097$\\
Harmonics & $.64042\pm.02867$ & $.09210\pm.00494$ & $.08878\pm.00420$ & $.09319\pm.00567$\\
Skeleton & $.52865\pm.01547$ & $.09697\pm.01247$ & $.08651\pm.01160$ & $.09744\pm.01171$\\\bottomrule
\end{tabular}
\end{table}

\subsection{Generalization across sensor layouts}
\label{app:layouts}
Fixed installations, such as prescribed airfoil sensing locations~\citep{willcox2006gappy}, motivate the primary fixed-layout experiments. To examine changing installations, we train three ACDM models from scratch with random layouts for the same 30+15 epochs. At each training window, 16 distinct points are sampled from the first fluid-grid layer next to the cylinder; the four snapshots share these coordinates and use their actual measurements. Both training stages use varying layouts. Splits, normalization, and the UVP reconstruction objective follow the primary ACDM protocol.

Each frozen checkpoint is then evaluated on six layouts, without layout-specific fine-tuning, over all 6,039 test fields. The two shifted layouts move the original sensor indices by one position in either direction along the boundary-candidate sequence; three further layouts are random configurations. Table~\ref{tab:layouts} compares these models with the original fixed-layout models. Random-layout training lowers changed-layout errors by 91.2--95.1\%, with improvement in all three seeds, while original-layout error increases from $0.01954$ to $0.03503$. The comparison demonstrates adaptation to multiple configurations with one trained model and quantifies the accuracy trade-off on the original installation.
\begin{table}[!htbp]
\centering\small
\caption{\textbf{Layout transfer without test-time fine-tuning.} Three-seed mean $\pm$ sample SD; each seed uses the same checkpoint for all six test layouts.}
\label{tab:layouts}
\begin{tabular}{lcc}\toprule
Test layout & Fixed-layout training & Random-layout training\\\midrule
Original & $\mathbf{0.01954\pm0.00261}$ & $0.03503\pm0.00165$\\
Boundary shift $-1$ & $0.56875\pm0.12238$ & $\mathbf{0.03673\pm0.00128}$\\
Boundary shift $+1$ & $0.37935\pm0.04045$ & $\mathbf{0.03355\pm0.00130}$\\
Random 1 & $0.52335\pm0.01002$ & $\mathbf{0.03372\pm0.00119}$\\
Random 2 & $0.51915\pm0.15701$ & $\mathbf{0.04048\pm0.00477}$\\
Random 3 & $1.00131\pm0.46028$ & $\mathbf{0.04905\pm0.00648}$\\\bottomrule
\end{tabular}
\end{table}

\subsection{Available history and query resolution}
\label{app:cold-start}
\paragraph{Shorter available histories.}
To quantify dependence on a complete M4 input, we evaluate frozen ACDM M4 models with one, two, three, or four available snapshots at the same 220 post-startup targets. These are truncated-history evaluations at fixed targets, not four successive physical startup times. Three-seed errors are $0.61838\pm0.14946$, $0.46538\pm0.14889$, $0.23852\pm0.07714$, and $0.02019\pm0.00258$, respectively. Accuracy improves as the expected history becomes available. Training with variable history lengths is a direct extension for cold-start operation.

\paragraph{Finer spatial queries.}
\label{app:resolution}
We query the same frozen FlowBench models at $1024\times256$, twice the training resolution along each axis, and compare with native-resolution ground truth rather than interpolated coarse targets. The diagnostic uses ten cases per family, one target time per case, and three training seeds. Fine-grid support excludes points whose coarse-grid neighborhood intersects the solid body, so both evaluations use valid fluid support. Table~\ref{tab:resolution} shows similar reconstruction errors at the two query resolutions. This assesses spatial querying and does not imply arbitrary-time interpolation.
\begin{table}[!htbp]
\centering\small
\caption{\textbf{Changing query resolution with fixed weights.} Three-seed means $\pm$ sample SD on the stated ten-case subsets.}
\label{tab:resolution}
\begin{tabular}{lcc}\toprule
Family & $512\times128$ & $1024\times256$\\\midrule
NURBS & $0.07273\pm0.00407$ & $0.07254\pm0.00406$\\
Harmonics & $0.08864\pm0.00915$ & $0.08846\pm0.00914$\\
Skeleton & $0.09631\pm0.00746$ & $0.09588\pm0.00744$\\\bottomrule
\end{tabular}
\end{table}

\subsection{ACDM reconstruction comparisons}
\label{app:gappy}
Table~\ref{tab:128inc-channels} complements the joint-error comparison in Table~\ref{tab:128inc} with velocity/pressure errors and parameter counts. All learned rows use the same complete-interval, three-seed evaluation. The classical and diffusion comparisons below examine two additional reconstruction strategies under the same sensing task.
\begin{table}[!htbp]
\centering\small
\caption{\textbf{Channelwise ACDM reconstruction and model size.} Complete-interval errors for the learned methods in Table~\ref{tab:128inc}. Joint errors report mean $\pm$ sample SD across seeds 123/456/789 over all 6,039 fields per seed. $^{\dagger}$Architecture-inspired local controls (Appendix~\ref{app:baselines}).}
\label{tab:128inc-channels}
\setlength{\tabcolsep}{3.5pt}
\begin{tabular*}{\linewidth}{@{\extracolsep{\fill}}lrrrrr@{}}
\toprule
Method & Joint & $u$ & $v$ & $p$ & Params.\\
\midrule
PySHRED~\citep{ye2025pyshred} & 0.0563 $\pm$ 0.0026 & 0.0511 & 0.0805 & 0.0395 & 0.46M\\
Senseiver~\citep{santos2023senseiver} & 0.0547 $\pm$ 0.0004 & 0.0590 & 0.0708 & 0.0205 & 1.34M\\
S-NOT$^{\dagger}$~\citep{liu2026snot} & 0.0254 $\pm$ 0.0015 & 0.0265 & 0.0312 & 0.0206 & 0.32M\\
FieldFormer$^{\dagger}$~\citep{bhardwaj2025fieldformer} & 0.0227 $\pm$ 0.0004 & 0.0228 & 0.0273 & 0.0200 & 0.35M\\
\midrule
Current-frame encoding & 0.0201 $\pm$ 0.0040 & 0.0197 & 0.0262 & 0.0167 & 0.92M\\
Joint-window encoding & 0.0256 $\pm$ 0.0047 & 0.0251 & 0.0337 & 0.0215 & 1.03M\\
Recurrent assimilation & 0.0214 $\pm$ 0.0015 & 0.0217 & 0.0262 & 0.0182 & 1.06M\\
\midrule
\method{} & \textbf{0.0195 $\pm$ 0.0026} & 0.0200 & 0.0247 & 0.0164 & 1.28M\\
\bottomrule
\end{tabular*}
\end{table}

\paragraph{Gappy POD.}
We fit POD bases using only the 70 ACDM training trajectories, with training-only centering and channel normalization. Single-frame POD fits individual fields; causal four-frame POD fits concatenated four-frame windows and reconstructs their final field. For a retained basis $V$ and sensor restriction $R$, coefficients minimize $\|RVb-y\|_2^2+\lambda\|b\|_2^2$, and the field estimate is $Vb$ plus the training mean. The four-frame version restricts all four frames to the same 16 sensor locations. Rank is selected from $\{4,8,16,24,32,48,64,96\}$ and relative ridge strength from $\{0,10^{-8},10^{-6},10^{-4},10^{-2},1,100\}$, scaled by $\operatorname{tr}((RV)^\top RV)/\operatorname{rank}(V)$. Selection minimizes mean joint error over all 5,490 validation targets. Bases use randomized SVD with 16 oversampling vectors and one power iteration. Test-time coefficient estimation uses measurements only.

On the complete 6,039-field test set, current-frame Gappy POD gives $0.19169$ and four-frame Gappy POD gives $0.15949$, compared with $0.01954\pm0.00261$ for \method{}. Each POD result uses one validation-selected configuration; the learned result summarizes three training seeds. Thus history improves the classical reconstruction, while the learned dual-path model has substantially lower error under the same observation protocol.

\paragraph{Diffusion-based PDE reconstruction.}
\label{app:diffusion}
We adapt the released DiffusionPDE~\citep{huang2024diffusionpde} and FunDPS~\citep{yao2025fundps} implementations to ACDM S16/M4 UVP reconstruction. Both priors are trained on all 70 training trajectories; all methods use the same 70/10/11 trajectory split, training-channel normalization, and observations at 16 sensors over four consecutive frames. Sampling combines the learned field prior with observation guidance and a mass-conservation diagnostic. Configuration selection uses validation fields, not test errors. The comparison uses one training seed (123) and one reconstruction per test field. Test targets are the fixed midpoint representatives of 20 temporal bins over the usual post-startup interval, giving 220 fields across all 11 test trajectories.

Learning-rate pilots consider $10^{-4}$ and $2\times10^{-4}$. Subsequent adaptation uses a six-hour phase cap and a three-hour continuation cap, with validation-guided checkpoint and sampling-configuration selection. The final validation comparison uses 50 fields; selected validation errors are $0.09219$ for DiffusionPDE and $0.10832$ for FunDPS. FunDPS uses its epoch-32 checkpoint, 1,000 sampling steps, and observation/physics guidance weights $300/0.01$. These capped adaptations evaluate reconstruction under the specified sensing task, not reproduction of either method's original benchmark or an equal-cost inference comparison.

Table~\ref{tab:diffusion} applies Eq.~\ref{eq:nrell2} to the full field and separately to the observed points and two spatial regions. Far downstream is the final streamwise quarter; near cylinder comprises fluid cells within two equivalent cylinder radii of the body center. \method{} achieves lower full-field, near-cylinder, and far-downstream errors in this comparison. The small sensor error of FunDPS does not translate into equally accurate recovery away from sensors. These single-seed adaptations extend baseline coverage without substituting for the three-seed full-interval comparisons.
\begin{table}[!htbp]
\centering\small
\caption{\textbf{Diffusion-based ACDM comparison.} One seed, 220 common test fields; lower is better. Regional metrics use the same normalized joint error within each region.}
\label{tab:diffusion}
\begin{tabular}{lrrrr}\toprule
Method & Full field & Sensors & Near cylinder & Far downstream\\\midrule
\method{} & $\mathbf{0.01856}$ & $0.02814$ & $\mathbf{0.01482}$ & $\mathbf{0.02733}$\\
DiffusionPDE~\citep{huang2024diffusionpde} & $0.07919$ & $0.03726$ & $0.01695$ & $0.13872$\\
FunDPS~\citep{yao2025fundps} & $0.11942$ & $\mathbf{0.00132}$ & $0.06550$ & $0.17902$\\\bottomrule
\end{tabular}
\end{table}

\subsection{Capacity-controlled observation access}
\label{app:tokenfree}
Table~\ref{tab:tokenfree-factorial} crosses assimilation off/on with three second-stage choices: continued Base training (C), a token-free correction (N), and observation-token correction (Q). All states initialize from the first snapshot; ``off'' disables subsequent assimilation. C continues updating Base for 15 epochs. N and Q train their readouts for 15 epochs with the same frozen, evaluation-mode Base within a setting and seed. N receives query coordinates, available geometry, and the three-channel Base output, but no observation tokens. The contrast Q versus N therefore tests direct observation access while controlling additional readout capacity.

ACDM uses seeds 1, 2, and 3 and the complete 6,039-field evaluation. FlowBench uses the corresponding three seed-matched Base/Q models and trains 18 new N heads, one per family, state setting, and seed. Its active N/Q heads contain 205,558/205,923 parameters (0.177\% difference). New N checkpoints minimize validation error on targets 214--224; the existing parent/Q selections use their original validation targets through 226. All FlowBench cells in this comparison are evaluated on targets 228, 230, \ldots, 240, disjoint from either selection range. Means first average frames within a case, then cases equally. Table~\ref{tab:tokenfree-seeds} provides seed-level values. Q improves on N in every seed and condition; this three-seed capacity comparison complements the ten-seed conditional-effects experiment.
\begin{table}[!htbp]
\centering\small
\caption{\textbf{Three-seed capacity-controlled factorial results.} C continues Base training; N and Q use the same frozen Base. All values use the evaluation ranges of Table~\ref{tab:tokenfree-factorial}.}
\label{tab:tokenfree-seeds}
\begin{tabular}{lrrrrrr}\toprule
Setting & State & Seed & C & N & Q & $N-Q$\\\midrule
ACDM Inc & 0 & 1 & 0.02412 & 0.02346 & 0.02224 & 0.00122\\
ACDM Inc & 0 & 2 & 0.02159 & 0.01932 & 0.01875 & 0.00057\\
ACDM Inc & 0 & 3 & 0.02779 & 0.02136 & 0.02026 & 0.00110\\
ACDM Inc & 1 & 1 & 0.02299 & 0.01947 & 0.01827 & 0.00120\\
ACDM Inc & 1 & 2 & 0.02466 & 0.02059 & 0.01872 & 0.00187\\
ACDM Inc & 1 & 3 & 0.02792 & 0.02713 & 0.02519 & 0.00194\\
NURBS & 0 & 1 & 0.12861 & 0.11059 & 0.08528 & 0.02532\\
NURBS & 0 & 2 & 0.11832 & 0.11720 & 0.09131 & 0.02590\\
NURBS & 0 & 3 & 0.12572 & 0.11593 & 0.08569 & 0.03024\\
NURBS & 1 & 1 & 0.09534 & 0.10641 & 0.07466 & 0.03175\\
NURBS & 1 & 2 & 0.10072 & 0.09321 & 0.08946 & 0.00376\\
NURBS & 1 & 3 & 0.09509 & 0.10326 & 0.07570 & 0.02757\\
Harmonics & 0 & 1 & 0.12898 & 0.12684 & 0.09496 & 0.03188\\
Harmonics & 0 & 2 & 0.14117 & 0.15004 & 0.10580 & 0.04424\\
Harmonics & 0 & 3 & 0.13200 & 0.12225 & 0.10053 & 0.02173\\
Harmonics & 1 & 1 & 0.12577 & 0.12178 & 0.09082 & 0.03096\\
Harmonics & 1 & 2 & 0.10989 & 0.11828 & 0.08601 & 0.03227\\
Harmonics & 1 & 3 & 0.11547 & 0.10730 & 0.08785 & 0.01946\\
Skeleton & 0 & 1 & 0.13879 & 0.15223 & 0.10349 & 0.04874\\
Skeleton & 0 & 2 & 0.14785 & 0.15762 & 0.10446 & 0.05316\\
Skeleton & 0 & 3 & 0.15096 & 0.14136 & 0.10541 & 0.03595\\
Skeleton & 1 & 1 & 0.13143 & 0.13857 & 0.09997 & 0.03860\\
Skeleton & 1 & 2 & 0.11211 & 0.11860 & 0.08622 & 0.03238\\
Skeleton & 1 & 3 & 0.12130 & 0.12335 & 0.09285 & 0.03049\\
\bottomrule\end{tabular}
\end{table}

\subsection{Sensor- and time-resolved sensitivity}
\label{app:sensitivity}
We intervene on each sensor at each observation time and recompute the complete model, including both paths. For a target $t$, one three-channel measurement $y_{\tau,s}$ is replaced with the training-channel mean while all coordinates and other observations stay fixed. This sets that reading to zero in normalized space. Let $\hat q$ and $\hat q^{(\tau,s)}$ denote the original and intervened final fields. For $n$ valid fluid points, we report
\begin{align}
 D_{\tau,s}&=\sqrt{\frac{1}{3n}\sum_{i,c}(\widetilde{\hat q}^{(\tau,s)}_{ic}-\widetilde{\hat q}_{ic})^2},\\
 \Delta E_{\tau,s}&=\nrelLtwo(\hat q^{(\tau,s)},q)-\nrelLtwo(\hat q,q).
\end{align}
$D$ measures output sensitivity; positive $\Delta E$ indicates reduced accuracy after replacement. These values characterize the specified input intervention rather than additive attribution percentages. The figures use case-specific color scales; sensor labels match heatmap columns, and rows identify the replaced input times.

The diagnostic uses three fixed cases per family and three training seeds. Every case has target frame 234 and input frames 222, 226, 230, and 234, labeled $t-12,t-8,t-4,t$. Each case/seed receives $4\times16=64$ independent interventions, giving 1,728 modified predictions in total. In Table~\ref{tab:sensitivity-summary}, each seed is first averaged over its family's three cases and 16 sensors; the table then reports the mean and sample SD of those three seed-level averages. It is not a full-dataset average. Figures~\ref{fig:sensitivity-nurbs}--\ref{fig:sensitivity-skeleton-3} retain the spatial locations and individual sensor/time patterns for all nine cases.

\begin{table}[!htbp]
\centering\small
\caption{\textbf{Temporal sensitivity in nine FlowBench cases.} Three-seed means $\pm$ sample SD after within-seed averaging over three cases per family and 16 sensors.}
\label{tab:sensitivity-summary}
\begin{tabular}{llcc}\toprule
Family & Input time & Output RMS change & Error change\\\midrule
NURBS & $t-12$ & $0.123\pm0.018$ & $0.112\pm0.023$\\
 & $t-8$ & $0.087\pm0.010$ & $0.069\pm0.011$\\
 & $t-4$ & $0.126\pm0.031$ & $0.113\pm0.037$\\
 & $t$ & $0.199\pm0.045$ & $0.208\pm0.062$\\
Harmonics & $t-12$ & $0.151\pm0.020$ & $0.114\pm0.029$\\
 & $t-8$ & $0.118\pm0.006$ & $0.078\pm0.015$\\
 & $t-4$ & $0.142\pm0.025$ & $0.109\pm0.032$\\
 & $t$ & $0.156\pm0.050$ & $0.122\pm0.057$\\
Skeleton & $t-12$ & $0.416\pm0.120$ & $0.353\pm0.124$\\
 & $t-8$ & $0.150\pm0.047$ & $0.096\pm0.055$\\
 & $t-4$ & $0.160\pm0.038$ & $0.103\pm0.041$\\
 & $t$ & $0.212\pm0.038$ & $0.161\pm0.030$\\
\bottomrule\end{tabular}
\end{table}

Current-time replacements give the largest mean output changes on NURBS and Harmonics, while the earliest input gives the largest mean change on Skeleton. These are descriptive patterns over the evaluated cases, not a claim that one temporal lag is universally most important.

\subsection{Streaming reconstruction and correction feedback}
\label{app:streaming}
\paragraph{State evolution and scoring.}
Each ACDM trajectory initializes once at frame 0 and continuously propagates and assimilates all 1,300 observations. The query branch uses the most recent four snapshots once available. We score targets 203, 205, \ldots, 1299: 549 fields per trajectory and 6,039 across the 11 test trajectories. The early, middle, and late summaries use targets 203--567, 569--933, and 935--1299, respectively, each containing 183 scored times. They summarize one continuous run, not separately reset segments. Temporal curves use this same scoring interval.

\paragraph{Feedback definition.}
Let $A_t\in\mathbb R^{256\times K}$ contain the current Gaussian weights at 256 fixed fluid anchors and let $R_t\in\mathbb R^{256\times3}$ contain query corrections there. We solve
\begin{equation}
 B_t=(A_t^\top A_t+0.01I)^{-1}A_t^\top R_t,
 \qquad a_t^{\mathrm{next}}=a_t+\eta B_t,
 \quad \eta\in\{0,0.1,0.3\}.
\end{equation}
The updated amplitudes enter the next recurrent transition after the current prediction; centers, scales, weights, and learned features are unchanged by this projection. Thus the intervention affects subsequent outputs rather than merely changing the final window prediction. Each variant trains with its own feedback rule.

\paragraph{Training and checkpoint selection.}
The three variants start from seed-matched pretrained models (seeds 123, 456, and 789). Streaming training uses a learning rate of $3\times10^{-5}$, weight decay $10^{-4}$, gradient clipping at 1, 256 sampled queries, and truncated backpropagation through 32 steps. The first 200 observations condition the state without a reconstruction loss or backpropagation through that prefix; supervision then follows the post-startup task. All variants use a maximum of 240 epochs, minimum 20 epochs, patience eight, relative validation-improvement threshold $0.005$, and up to two learning-rate reductions by $0.3$ before stopping. The checkpoint minimizing full validation error across each run is selected.

\begin{figure}[!htbp]
\centering\includegraphics[width=\linewidth]{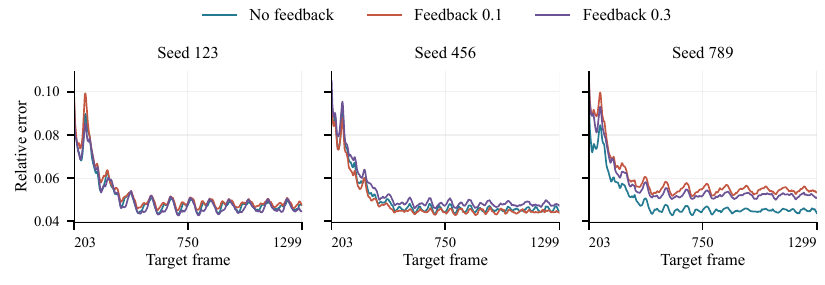}
\caption{\textbf{Streaming reconstruction without re-initialization.} Panels show three training seeds over the scoring interval, targets 203, 205, $\ldots$, 1299. Curves average the 11 test trajectories at each target. Each trajectory evolves continuously from frame 0; the plotted interval follows state conditioning.}
\label{fig:streaming-curves}
\end{figure}

Table~\ref{tab:streaming-seeds} reports the selected epochs and per-seed test results. Non-writeback has the lowest three-seed mean under this protocol. Its segment means decrease from $0.05845$ to $0.04588$ and then remain at $0.04583$, supporting stable reconstruction accuracy over the scored long horizon. Figure~\ref{fig:streaming-curves} resolves the temporal error within that interval for each seed and feedback rule.
\begin{table}[!htbp]
\centering\small
\caption{\textbf{Streaming model selection and test errors.} All test summaries use the same continuous, non-resetting trajectory evaluations.}
\label{tab:streaming-seeds}
\begin{tabular}{rrr rrrrr}\toprule
Seed & Feedback & Final epoch & Selected & Overall & Early & Middle & Late\\\midrule
123 & $0$ & 196 & 195 & .050975 & .058854 & .047050 & .047021\\
123 & $.1$ & 214 & 208 & .052581 & .061272 & .048252 & .048220\\
123 & $.3$ & 214 & 208 & .050343 & .058227 & .046356 & .046447\\
456 & $0$ & 240 & 236 & .050016 & .059021 & .045570 & .045457\\
456 & $.1$ & 240 & 240 & .048788 & .057323 & .044551 & .044490\\
456 & $.3$ & 208 & 202 & .052748 & .062252 & .048070 & .047922\\
789 & $0$ & 240 & 240 & .049163 & .057475 & .045012 & .045002\\
789 & $.1$ & 153 & 151 & .058820 & .067555 & .054463 & .054442\\
789 & $.3$ & 184 & 181 & .056241 & .064640 & .052061 & .052022\\\bottomrule
\end{tabular}
\end{table}
\FloatBarrier
\subsection{Gaussian and latent-token state representations}
\label{app:latent-state}
We compare the Gaussian state with a latent-token alternative while retaining both observation paths. The alternative replaces 64 Gaussian primitives with 64 latent vectors of width 104, matching the $64\times104=6{,}656$ dynamic state scalars. It replaces Gaussian-specific propagation, assimilation, and spatial readout with learned token updates and a coordinate-conditioned token readout; the separate observation-based query correction remains. Total parameter counts are 1,279,611 for latent tokens and 1,280,636 for the Gaussian model, a difference of $0.080\%$.

Both representations use the ACDM 70/10/11 trajectory split, 16 fixed sensors, four-frame observation windows, training-channel normalization, and the joint UVP reconstruction metric. Both follow the same two-stage schedule: train Base for 30 epochs, freeze the validation-selected Base checkpoint, and train query correction for 15 epochs. Checkpoints minimize validation group-mean relative $L^2$; latent-token head selections are epochs 15, 14, and 15 for seeds 123, 456, and 789. The Gaussian comparison uses the original models selected under this protocol. Each seed is evaluated on all 6,039 test fields: 549 targets per held-out trajectory at frames 203, 205, $\ldots$, 1299.

Table~\ref{tab:latent-state} reports individual seeds and their mean and sample standard deviation. The Gaussian representation has $8.19\%$ lower mean reconstruction error in this comparison. This supports its empirical value within the dual-path framework, which can also be instantiated with latent-token states.

\begin{table}[!htbp]
\centering\small
\caption{\textbf{State-representation comparison on ACDM.} Both variants retain state assimilation and query correction, with equally sized dynamic states and 30+15 training epochs. Errors use the complete test interval; lower is better.}
\label{tab:latent-state}
\begin{tabular}{lrrrr}
\toprule
State representation & Seed 123 & Seed 456 & Seed 789 & Mean $\pm$ SD\\
\midrule
Latent tokens & $0.022437$ & $0.019820$ & $0.021585$ & $0.02128\pm0.00134$\\
Gaussian state & $0.018955$ & $0.017269$ & $0.022391$ & $\mathbf{0.01954\pm0.00261}$\\
\bottomrule
\end{tabular}
\end{table}
\FloatBarrier
\noindent\begin{minipage}{\linewidth}
\centering
\captionsetup{type=figure}
\includegraphics[width=\linewidth]{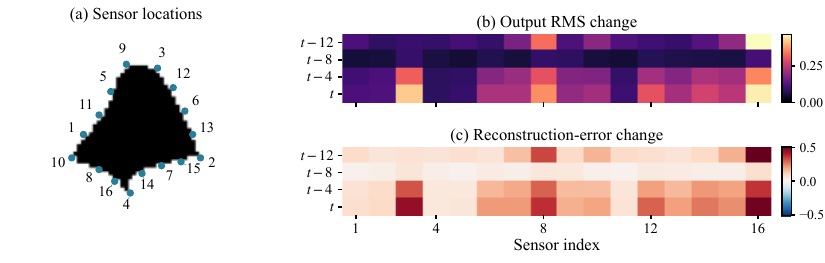}
\caption{\textbf{NURBS, 100/Re\_141.} Sensor--time sensitivity at $t=234$ (three-seed means).}
\label{fig:sensitivity-nurbs}
\end{minipage}\par\smallskip
\noindent\begin{minipage}{\linewidth}
\centering
\captionsetup{type=figure}
\includegraphics[width=\linewidth]{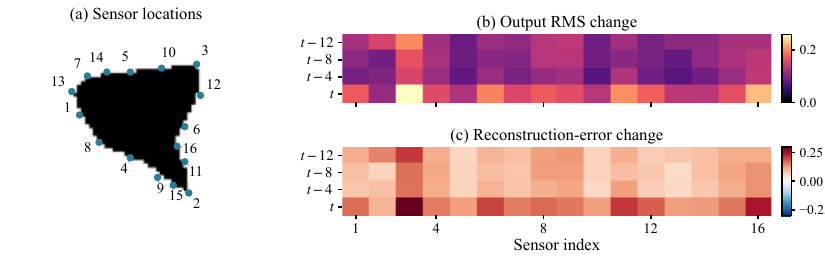}
\caption{\textbf{NURBS, 1/Re\_111.} Sensor--time sensitivity at $t=234$ (three-seed means).}
\label{fig:sensitivity-nurbs-2}
\end{minipage}\par\smallskip
\noindent\begin{minipage}{\linewidth}
\centering
\captionsetup{type=figure}
\includegraphics[width=\linewidth]{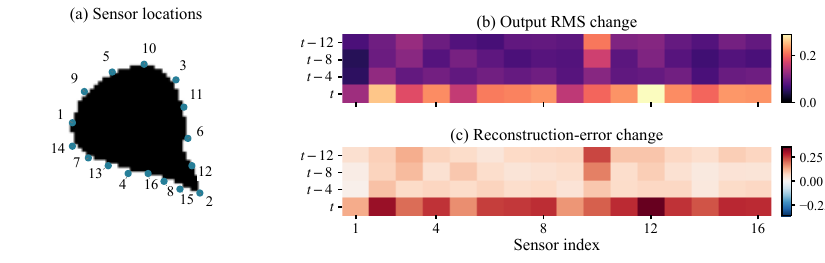}
\caption{\textbf{NURBS, 43/Re\_112.} Sensor--time sensitivity at $t=234$ (three-seed means).}
\label{fig:sensitivity-nurbs-3}
\end{minipage}\par\smallskip
\noindent\begin{minipage}{\linewidth}
\centering
\captionsetup{type=figure}
\includegraphics[width=\linewidth]{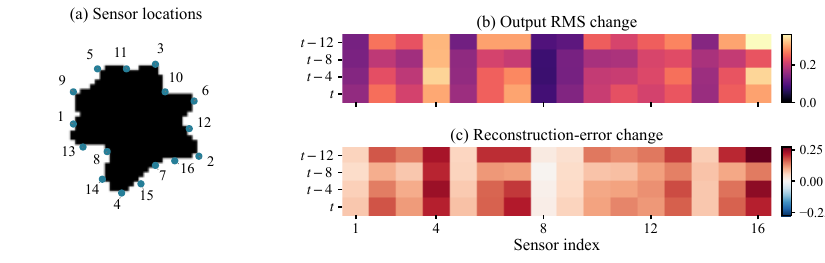}
\caption{\textbf{Harmonics, 2/Re\_342.} Sensor--time sensitivity at $t=234$ (three-seed means).}
\label{fig:sensitivity-harmonics}
\end{minipage}\par\smallskip
\noindent\begin{minipage}{\linewidth}
\centering
\captionsetup{type=figure}
\includegraphics[width=\linewidth]{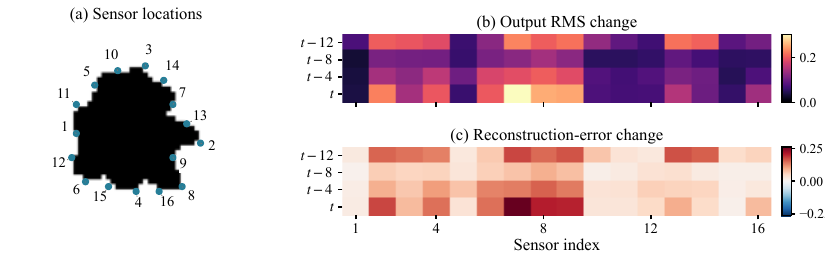}
\caption{\textbf{Harmonics, 42/Re\_672.} Sensor--time sensitivity at $t=234$ (three-seed means).}
\label{fig:sensitivity-harmonics-2}
\end{minipage}\par\smallskip
\noindent\begin{minipage}{\linewidth}
\centering
\captionsetup{type=figure}
\includegraphics[width=\linewidth]{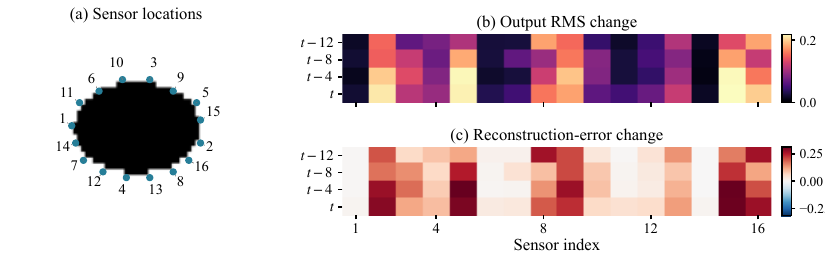}
\caption{\textbf{Harmonics, 95/Re\_633.} Sensor--time sensitivity at $t=234$ (three-seed means).}
\label{fig:sensitivity-harmonics-3}
\end{minipage}\par\smallskip
\noindent\begin{minipage}{\linewidth}
\centering
\captionsetup{type=figure}
\includegraphics[width=\linewidth]{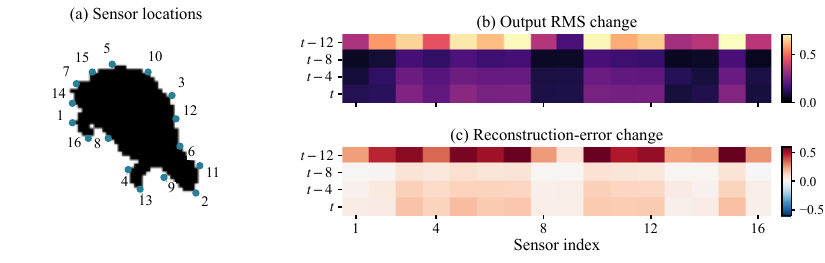}
\caption{\textbf{Skeleton, 100/Re\_586.} Sensor--time sensitivity at $t=234$ (three-seed means).}
\label{fig:sensitivity-skeleton}
\end{minipage}\par\smallskip
\noindent\begin{minipage}{\linewidth}
\centering
\captionsetup{type=figure}
\includegraphics[width=\linewidth]{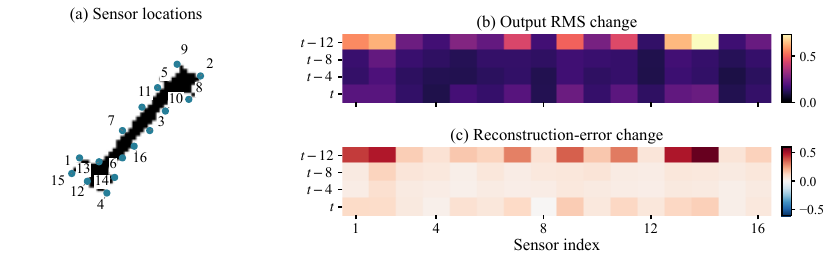}
\caption{\textbf{Skeleton, 1/Re\_208.} Sensor--time sensitivity at $t=234$ (three-seed means).}
\label{fig:sensitivity-skeleton-2}
\end{minipage}\par\smallskip
\noindent\begin{minipage}{\linewidth}
\centering
\captionsetup{type=figure}
\includegraphics[width=\linewidth]{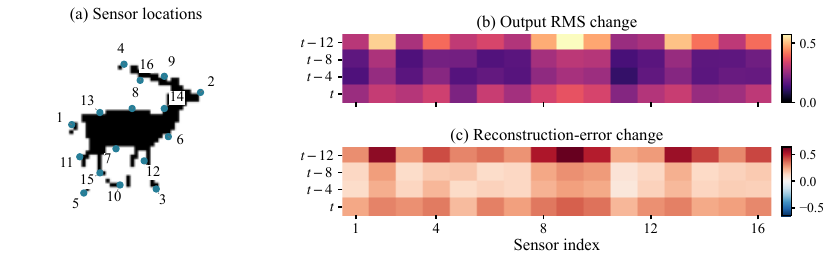}
\caption{\textbf{Skeleton, 45/Re\_111.} Sensor--time sensitivity at $t=234$ (three-seed means).}
\label{fig:sensitivity-skeleton-3}
\end{minipage}\par\smallskip

\end{document}